\documentclass[11pt]{article}

\usepackage[preprint]{acl}

\usepackage{times}
\usepackage{latexsym}

\usepackage[T1]{fontenc}

\usepackage[utf8]{inputenc}

\usepackage{microtype}

\usepackage{inconsolata}

\usepackage{graphicx}

\usepackage{amsmath}
\usepackage{amsfonts}
\usepackage{amssymb}

\usepackage{booktabs}
\usepackage{makecell}
\usepackage{array}
\usepackage{tabularx}
\usepackage{multirow}

\title{This Is Not a Competition: Modeling Interactions Between Word Senses\\in a Diachronic Polysemy Dataset Using Replicator Dynamics}

\author{Michal Olbrich \\
  Charles University Prague \\
  \texttt{olbrich@ufal.mff.cuni.cz} \\\And
  Andreas Baumann \\
  University of Vienna \\
  \texttt{andreas.baumann@univie.ac.at} \\}

\begin{document}
\maketitle
\begin{abstract}

The relative frequencies of a word's senses change over time as a reflex of interactions between them. Although lexical semantic change has been extensively studied from both theoretical and, more recently, computational perspectives, the nature of interactions between individual word senses and how they evolve has not yet been systematically investigated.
Here, we model this evolutionary interplay within the framework of Evolutionary Game Theory using replicator dynamics, a system of ordinary differential equations modeling scenarios such as competition, predation, and cooperation, governed by a matrix of interaction coefficients. To estimate these coefficients from empirical data, we employ methodology based on nonlinear least-squares optimization for fitting the evolutionary model to observed trajectories of word-sense frequencies. 
Our experiments show that cooperation is the most common interaction type for words with two senses, whereas predation dominates among words with three senses. Surprisingly, direct competition is not the prevailing interaction type, despite being one of the most frequently discussed mechanisms in theories of lexical semantic change.
\end{abstract}


\section{Introduction}

\begin{figure}[ht]

  \includegraphics[width=\columnwidth]{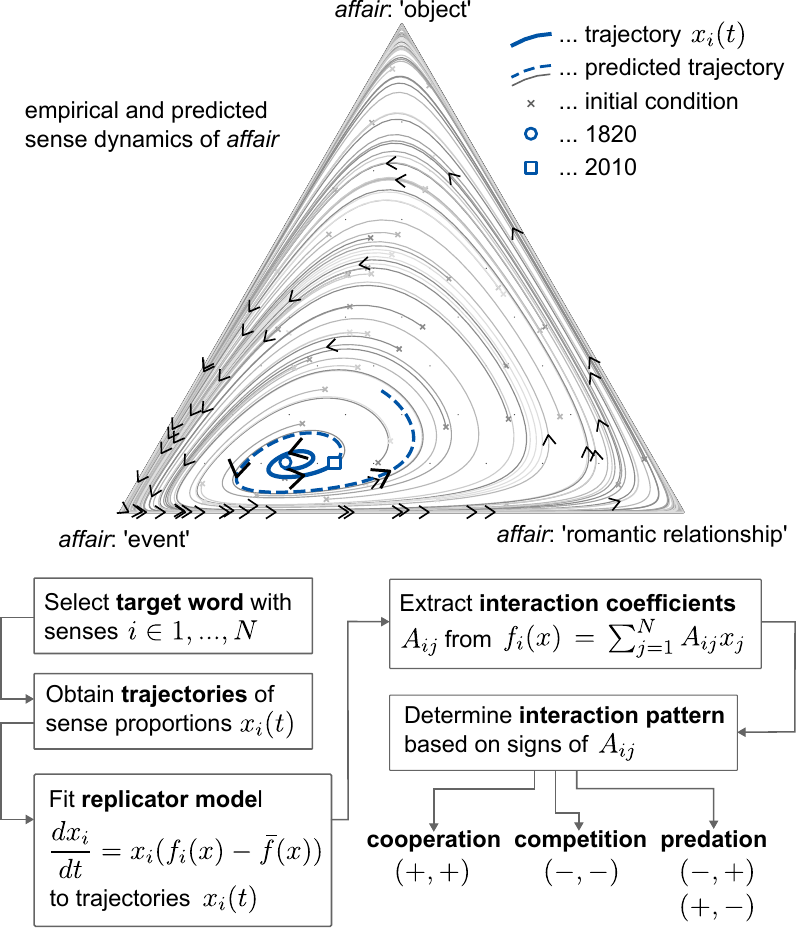}

    \caption{Top: Empirical (solid, blue) and predicted (gray/dashed) trajectories in the 2-simplex depicting oscillating dynamics among three senses of the noun \textit{affair}: (1) `event', (2) `romantic relationship', (3) `object of a particular type' as per Oxford English Dictionary. Here, the 2-simplex represents the space of all possible probability distributions of senses (1-3). Bottom: Modeling workflow, from target word to resulting type of interaction among two senses: cooperation, competition, and predation.}
  \label{fig:affair}
\end{figure}

The evolution of word meaning is perhaps one of the most salient aspects of language change. It is no wonder, then, that considerable efforts went into mapping out the semantic change of words both through traditional lexicographic and historical-linguistic approaches as well as by means of computational methods. In particular the latter field has skyrocketed since the establishment of modern NLP technology more than a decade ago \cite{kutuzov-etal-2018-diachronic,tahmasebi2021survey,schlechtweg-etal-2019-wind, schlechtweg2025sense,lietard2026cale}. Thus, lexical semantic change detection (LSCD) has emerged as a significant sub-field of computational linguistics and NLP, as witnessed by regular competitions and workshops, transferring state-of-the-art NLP methods to the study of lexico-semantic change \cite{schlechtweg2020semeval}.

Much of this research is concerned with the question of which words change, and whether some word senses become more dominant than others. Questions like this are, of course, central for our understanding of how linguistic cognition works. Indeed, research on language cognition and evolution has shown that whether interactions between \textit{words} referring to the same meaning, i.e., instances of onomasiological ambiguity, are competitive or cooperative is modulated by properties of a word's semantic neighborhood \cite{mirman2008attractor,chen2012competition} and communicative need \cite{karjus2020communicative}.

Less is known, however, about how word \textit{senses} interact in lexico-semantic change, i.e., semasiological ambiguity in polysemous words such as \textit{affair}, which can mean `event', `romantic relationship', or `object of a particular type' (like \textit{metal affair}; Figure \ref{fig:affair}).
A study that is important in this regard is \citet{hu2019diachronic} who have derived trajectories of word senses based on historical and lexicographic English data through word-sense disambiguation (WSD) methods. While their study has received much attention for their computational advancements and provided data, we think that their theoretically more interesting contribution lies in their ecologically inspired assessment of how word senses compete or indeed cooperate. Their analysis was taken up by \citet{kali2024cognitive} who find that senses tend to decline in sparse semantic neighborhoods, highlighting differences between word interaction and sense interaction.

The operationalization of sense competition and cooperation in \citet{hu2019diachronic}, though, is methodologically problematic for two reasons. First, they use correlation coefficients to measure the extent to which senses cooperation, precluding the possibility of formally operationalized mechanistic explanations. Second, they measure competition by examining if one sense declines while another one grows in relative frequency. This, however, conflates two fundamental but, crucially, distinct interaction patterns well-known in (evolutionary) ecology and population dynamics: predation (where one sense benefits at the expense of another sense) and competition (where both senses inhibit, i.e., harm, each other).

In the present study, which builds on this research, we go a step further and propose the usage of the mathematical framework of evolutionary game theory (EGT), and in particular the replicator model, to rigorously analyze and disentangle different interaction patterns in the evolution of a word's senses. We show that EGT, applied to empirical trajectories of word senses derived through WSD, not only allows to identify potential cases of sense cooperation, but also to differentiate between predation and competition, both of which are similar on the surface, but result from different underlying mechanisms (see workflow in Figure \ref{fig:affair}, bottom). 
In fact, our results suggest that competition is not the most prevalent interaction type in sense dynamics.
Furthermore, we examine the possibility of oscillating dynamics in sense interaction, where senses replace each other in a rock-paper-scissors manner driven by predatory interactions. This is exemplified by the dynamics of the senses of the noun \textit{affair} in Figure \ref{fig:affair} (top). It shows how the noun's sense distribution evolves over time for empirically attested and theoretically possible initial conditions.

Extending our analysis to a set of about 1,500 English lemmas, we empirically measure how common each of these scenarios (i.e., cooperation, competition, predation) is in the history of English through the past 200 years, and discuss theoretical consequences and further avenues for studying language evolution and cognition that our research entails.\footnote{In the present study, we adopt a broad definition of semasiological ambiguity, covering polysemy (two historically related senses mapping to one form, like \textit{mess}, `soup' vs. `disorder'), homonymy (historically unrelated but formally equivalent words, such as \textit{bat}, `flying mammal belonging to the Chiroptera', vs. \textit{bat}, `club'), as well as instances of them featuring conversions (e.g., verbal and nominal uses of \textit{play}). That is, we consider all cases of lexical ambiguity as long as there is a mapping from one form to at least two senses \cite{valera2020polysemy}.} 






\section{Background}

\subsection{Replicator Dynamics in EGT} \label{replicator_dynamics}

Several modeling paradigms can be employed to study interactions among (populations characterized by) different traits, strategies, or phenotypic setups. Prominent approaches in evolutionary biology are the Lotka-Volterra model, the Price equation, adaptive dynamics, and replicator dynamics, all of which have found applications in the study of language \cite{BaumannRitt2026} and are mathematically related to each other \cite{schuster1983replicator,PageNowak2002}. 

In this study, we draw on the replicator model \cite{schuster1983replicator,hofbauer1998evolutionary,Nowak2006}, which is particularly useful for studying dynamics of polysemy. The replicator model describes the evolution of frequencies of strategies in a population. Mathematically, it consists of a system of ordinary differential equations (ODE) that describes the change in the relative frequencies of $N$ individual strategies within a single population. The basic form of the model is

\begin{equation}
  \frac{dx_i}{dt} = x_i(f_i(x)-\bar{f}(x)),
\label{eq:replicator}
\end{equation}
where \(x_i\) denotes the relative frequency of strategy $i \in {1,...,N}$, so that $x=(x_1,...x_N)$, \(f_i(x)\) its fitness, and \(\bar{f}(x)\) the average fitness of the entire population. Note that $x_i$ is a function of time $t$. The fundamental assumption in EGT is that individuals receive payoffs through interactions depending on their chosen strategies, and that the received payoff translates into fitness. The fitness of each strategy can be determined by a \textbf{payoff matrix} \(A\) through 
$f_i(x) = \sum_{j=1}^N A_{ij}x_j$,
where \(A_{ij}\) represents the payoff resulting from the interaction between strategies \(i\) and \(j\). More specifically, when an individual with strategy $i$ interacts with an individual with strategy $j$, the former obtains the payoff $A_{ij}$, whereas the latter receives $A_{ji}$. If $i=j$ both receive the same payoff $A_{ii}$ in the diagonal. 



The model in (\ref{eq:replicator}) thus captures a process in which strategies with above-average fitness gradually increase their relative frequency, while less successful strategies lose representation. Unlike other models like the Lotka-Volterra equation, replicator dynamics operate on the relative frequencies of strategies, whose sum remains constant, i.e., $\sum_{i=1}^N x_i = 1$.
This property makes replicator dynamics particularly suitable for modeling systems in which the competing variants represent alternative states of the same entity, such as alternative senses in polysemy, where a change in the frequency of one sense directly affects the relative frequencies of the remaining senses.

\subsection{Types of Games and Strategies} \label{game_types}

Several basic types of interactions can occur between individual strategies. These interactions can be classified according to the signs of the corresponding interaction coefficients, i.e., payoffs $A_{ij}$, which determine whether one strategy supports, suppresses, or has no effect on another strategy.
Let us start with the simplest class of games, namely games with two strategies. In all examples, we use the so-called zero-diagonal form. This representation simplifies and makes the notation more transparent. In the context of replicator dynamics, diagonal elements can be removed by an appropriate transformation of the interaction matrix without changing the resulting dynamics \cite{hofbauer1998evolutionary}. Moreover, in the context of polysemy modeling, self-interactions do not have a natural interpretation. Therefore, the use of a zero-diagonal representation facilitates the interpretation of individual interaction coefficients and simultaneously reduces the number of estimated parameters.

The first type of interaction is \textbf{cooperation}, also referred to as \textbf{mutualism}. In this case, both coefficients have positive signs, corresponding to a situation where both strategies mutually support each other. In sign notation, this interaction is denoted as  \((+,+)\). Such interactions result in a stable internal equilibrium in which both strategies coexist in the long term. An interaction matrix corresponding to this situation has the following form:

\begin{equation}
A =
\begin{bmatrix}
0 & a  \\
b & 0  \\
\end{bmatrix},
\label{eq:mutualism}
\end{equation}
with $a,b>0$, Another type of interaction is \textbf{predation}, or \textbf{parasitism}. In this case, one coefficient is positive and the other negative  \((+,-)/(-,+)\). The strategy that receives a positive payoff from the interaction eventually ousts the other strategy. An example of such an interaction matrix is

\begin{equation}
A =
\begin{bmatrix}
0 & -a  \\
b & 0  \\
\end{bmatrix}.
\label{eq:predation}
\end{equation}
In this scenario, there is one stable equilibrium, where the population consists only of strategy 2.

Finally, in \textbf{competition}  \((-,-)\) both off-diagonal coefficients are negative, i.e., both strategies negatively affect each other. Eventually, one strategy prevails and the other one is eliminated:

\begin{equation}
A =
\begin{bmatrix}
0 & -a  \\
-b & 0  \\
\end{bmatrix}.
\label{eq:competition}
\end{equation}
Both predation and competition eventually eliminate one strategy, but unlike predation, the outcome of competition depends on the initial conditions. An unstable mixed equilibrium separates two stable pure equilibria, so the initial distribution determines which strategy ultimately dominates.

Interactions with one zero coefficient correspond to \textbf{commensalism} \((0,+)/(+,0)\) or \textbf{amensalism} \((0,-)/(-,0)\), while two zero coefficients correspond to \textbf{neutralism} \((0,0)\), in which the strategies do not affect one another. These cases are relatively rare and play a minor role in semantic interactions.



While games with two strategies can often be described using a simple classification of pairwise interactions based on the signs of individual coefficients, the behavior of systems with multiple strategies becomes considerably more complex. The evolution of strategy frequencies is determined by the entire structure of the interaction matrix and depends on the combination of all pairwise relationships between strategies.

Several types of long-term dynamical behavior can be distinguished. The system may converge to an equilibrium point in which a single strategy becomes dominant, or multiple strategies may coexist within a stable equilibrium. In some cases, unstable equilibrium points or periodic oscillations may emerge, where no strategy achieves long-term dominance and the relative frequencies of strategies change cyclically over time.

These different types of dynamical behavior can be partially characterized by the structure and sign patterns of interaction matrices. The analysis of coefficient signs will be used in this work to interpret relationships between meanings and to classify types of meaning competition within polysemy.

A frequently used example of dynamics described by replicator models is the game of \textit{rock-paper-scissors}. This game represents a \textbf{oscillating} system of three strategies, where each strategy defeats one of the other strategies while being defeated by the remaining one. Therefore, no strategy is absolutely dominant (as in Figure \ref{fig:affair}). The interaction matrix for this game (with $a,b,c_i,d_i>0$) can be written as

\begin{equation}
A =
\begin{bmatrix}
0 & -c_1 & a \\
d_1 & 0 & -c_2 \\
-b & d_2 & 0
\end{bmatrix}.
\label{eq:rps}
\end{equation}


\subsection{EGT in the Study of Language Change}

The application of EGT in the study of language evolution and change is certainly not new. For one, EGT and replicator dynamics and extensions of it were employed to study the competition \textit{between} languages \citep{NowakKomarova2001,NowakEtAl2002,MitchenerNowak2004, Nowak2006, BoissonneaultVogt2021,Kauhanen2020,UriarteSperlich2021}. 

For modeling dynamics of linguistic entities and strategies \textit{within} languages, the replicator model was used to study the dynamics of phonemes \cite{deBoer2000} and stress patterns \cite{BaumannRitt2017} on the phonological level, the stability of words \cite{Nowak2000} on the lexical level, and the interaction between constructions, i.e., grammatical strategies \cite{Zehentner2021}. 

In semantics and pragmatics, EGT has been a staple analytical method since more that half a century. Building on Lewis' \textit{signaling game} \cite{lewis1969convention}, the field of mathematical semantics and pragmatics has studied dynamics in how strategies of mapping meanings to forms evolve \cite{Jaeger2007,Pawlowitsch2008,MuehlenberndFranke2012a,MuehlenberndFranke2012b,LenaertsEtAl2005,LenaertsDeVylder2006} and the role that uncertainty and ambiguity play in this regard \cite{PawlowitschEtAl2011, CorreiaFranke2019,MuehlenberndSolt2022,muhlenbernd2025population}.

The latter is of particular interest to the study of lexical ambiguity. The emergence of onomasiological ambiguity, i.e., synonymy, was explicitly studied by \citet{PawlowitschEtAl2011} by means of replicator dynamics. They show how neutral mutation can drive linguistic diversification of the lexicon to ultimately yield distinct varieties. The emergence of semasiological ambiguity, i.e., the establishment of polysemy in the competition of senses, in turn was studied by \citet{BaumannStephanRoth2023} within the framework of adaptive dynamics, an extension of EGT that allows for capturing population-dynamic detail \cite{PageNowak2002}. They show that stable polysemy results from a combination of low lexical frequency, fine-grained semantic perception, and biases for non-conformist behavior.

Notably, research employing replicator models so far has focused on \textit{theoretical} analysis. That is, as is common practice in the field of mathematical biology, models are used to predict, which scenarios are theoretically possible in principle. 
Although approaches like that of \citet{PawlowitschEtAl2011}, \citet{Zehentner2021}, and  \citet{BaumannStephanRoth2023} do complement their theoretical analysis with linguistic examples and empirical evidence for analytically predicted outcomes the equations that constitute the replicator model, i.e. (\ref{eq:replicator}), were, as far as we now, never directly fitted to actual frequency trajectories of senses in the study of semantic evolution (or linguistic evolution more generally, for that matter). Doing so, however, allows to empirically investigate payoffs, i.e., interaction coefficients, and in turn patterns of interactions as described in the previous section directly. This is the gap that we fill in the present contribution. Here we take inspiration from computational-biology studies like \citet{ayala1973competition}, \citet{muhlbauer2020gauser}, and \citet{bukkuri2024cell}, who fitted Lotka-Volterra models and replicator models, respectively, to real data.


\section{Data}

While corpus frequencies provide information about the usage of linguistic units, studying semantic competition requires access to individual word senses. Since these cannot be obtained directly from raw corpus data, they must either be identified from semantic representations or derived from a semantically annotated resource.

In this research we make use of the publicly available dataset created by \citet{hu2019diachronic}\footnote{\url{https://github.com/iris2hu/diachronic-sense-modeling}}.
The dataset combines diachronic information about the evolution of word senses extracted from the Oxford English Dictionary (OED)\footnote{\url{https://en.oxforddictionaries.com/}} with estimates of their relative frequencies across individual decades. 

In this dataset, frequency information for each of the $N$ senses of a given word was obtained from  COHA, a genre balanced corpus containing English texts from 1810 to 2009\footnote{\url{https://corpus.byu.edu/coha/}}, through a word-sense disambiguation algorithm based on BERT embeddings \cite{devlin2019bert}. 
Their procedure produced diachronic sense-frequency time series for 3,220 polysemous words. For each word, there is a set of $N$ time series $x_i(t)$, one for each of the word's senses $i\in {1,...,N}$, with time $t\in{1810s, 1820s,..., 1990s, 2000s}$ measured in decades. For each time point $t$, $\sum_i x_i(t) = 1$. Thus, \citeposs{hu2019diachronic} dataset can be used directly as input for our replicator models capturing the interaction between a single word's $N$ senses.


\section{Methods}

We use the replicator equation (\ref{eq:replicator}) to model interactions between word senses. More specifically, we conceptualize each of a word's $N$ senses as a strategy $i=1,...,N$ in that model and trace the evolution of the relative frequency $x_i$ of each sense. We consider the evolution of each word independently from each other, that is, we only consider within-word dynamics, but not interactions of senses across words. Note that we do not need to commit to a specific interpretation of what the actual entities are in the population: $x_i$ could denote the (empirically measurable) frequency of externalized sense utterances, cognitively represented exemplars, or indeed individuals that use a certain sense or distribution of senses \cite{croft2002darwinization}.    

In this section, we explain the procedure for fitting the ODE in (\ref{eq:replicator}) using nonlinear least-squares optimization and the subsequent identification of the model parameters, i.e., the payoffs of the interaction matrix $A$. Finally, we describe how estimated interaction matrices can be grouped into canonical game types, depending on their sign patterns. This allows us to examine the distribution of game types in the dataset.
\footnote{\url{https://github.com/MichalOlbrich/polysemy-replicator/releases/tag/v1.0}}

\subsection{Fitting Empirical Time Series Using ODEs}


The parameter estimation task is formulated as an optimization problem whose objective is to find model parameters that allow the simulated trajectories to approximate the observed data as closely as possible. Parameter estimation is performed using nonlinear least-squares optimization.
For this purpose, we employ the \texttt{least\_squares} function from the \texttt{scipy.optimize} module\footnote{\url{https://docs.scipy.org/doc/scipy/reference/optimize.html}}.
Formally, we seek the parameter vector \(\theta\) that minimizes the sum of squared differences between the observed and simulated values of all strategies at all time points:

\begin{align}
\theta^* =
\arg\min_{\theta}
\sum_{t=1}^{T}
\sum_{i=1}^{N}
\left(
x_i^{\mathrm{obs}}(t)
-
x_i^{\mathrm{model}}(t,\theta)
\right)^2.
\label{eq:least_squares}
\end{align}

In our case, the optimized parameters \(\theta\) consist of the elements of the interaction matrix \(A\) together with the initial conditions of the system, i.e., the initial population values \(x_i(t=0)\). For replicator dynamics, the interaction matrix is represented with a zero diagonal, reflecting the assumption that self-interaction of a sense is not considered.

In principle, the initial conditions could be fixed to the values observed at the first time point. However, this approach forces the simulated trajectory to pass exactly through the initial observation, which may contain noise or inaccuracies due to the limited quality of historical data. This issue is particularly relevant for the earliest periods, where corpus data tend to be less reliable. For this reason, we optimize not only the interaction matrix but also the initial state of the system. Consequently, the optimization process searches both for the interaction structure between competing senses and for their most likely initial distribution.

\subsubsection{Numerical Solution of ODEs}

Unlike classical linear regression, the predicted values are not given by an explicit analytical expression. Instead, they are obtained by numerically solving the system of ODEs for the current parameter values. Consequently, each evaluation of the loss function requires a numerical simulation of the dynamics, making the optimization problem computationally much more demanding.

To numerically solve the system of ODEs, we use the \texttt{solve\_ivp} function from the \texttt{scipy.integrate} module\footnote{\url{https://docs.scipy.org/doc/scipy/reference/generated/scipy.integrate.solve_ivp.html}}. This function solves the \textit{initial value problem} for systems of ODEs. One of its key parameters is the choice of the numerical integration method.
In this work, we employ the \texttt{LSODA} solver, which automatically detects stiff systems of ODEs and switches between the Adams method and the backward differentiation formula depending on the characteristics of the problem. In addition, LSODA adaptively adjusts the integration step size, allowing it to efficiently handle both smooth trajectories and regions with rapid changes while maintaining the desired numerical accuracy.
During optimization, the replicator model may temporarily generate numerically challenging trajectories, particularly under poor parameter initialization. The adaptive properties of LSODA provide a more robust optimization process than using a fixed numerical integration method.

\subsubsection{Parameter Optimization}

Since solving the system of ODEs and the subsequent parameter estimation constitute a nonlinear optimization problem with potentially many local minima, the final solution depends on the initial parameter values from which the optimization starts. To increase the probability of finding a high-quality solution, we employ \textbf{multi-start optimization}, in which the optimization procedure is repeated using different parameter initializations.

Our experiments showed that ten optimization restarts provide a reasonable compromise between computational cost and solution stability. The final model is selected as the solution with the lowest value of the loss function. The elements of the interaction matrix \(A\) are initialized independently from a uniform distribution over the interval \((-2,2)\). This interval represents a compromise between providing a sufficiently large parameter space and maintaining numerical stability during optimization. The population values \(x_i(t=0)\) are initialized from the first observed time point with an additional random offset sampled uniformly from the interval \((-0.1,0.1)\). They are then normalized to satisfy $\sum_i x_i(t=0)=1$.

In addition to the optimization procedures described above, we apply \textit{L2 regularization} with the parameter \(\lambda=0.01\), which penalizes excessively large values of the interaction matrix and helps prevent model overfitting. As the evaluation metric, we use the value of the loss function defined in Equation~\ref{eq:least_squares}, which measures the agreement between the simulated and observed time series.

\subsection{Root Mean Square Error}

To assess goodness of fit, we report the root mean square error (RMSE), calculated by dividing the sum of squared residuals by the total number of sense--time observations and taking the square root:
Let $e_{it} = x_i^{\mathrm{obs}}(t) - x_i^{\mathrm{model}}(t,\theta^*)$ denote the residual for sense $i$ at time point $t$. We calculate the RMSE as:
\begin{equation}
\mathrm{RMSE} =
\sqrt{
\frac{1}{NT}
\sum_{t=1}^{T}\sum_{i=1}^{N} e_{it}^{2}
}.
\label{eq:rmse}
\end{equation}

Normalizing by the number of observations facilitates comparisons between lemmas with different numbers of senses or time points. Since the RMSE is expressed in the same units as the population proportions, it also provides an interpretable indication of the typical scale of the discrepancy between observed and simulated values. We report the mean RMSE across lemmas as a summary of overall fit quality, use RMSE thresholds to filter out poor fits, and examine whether the distributions of inferred interaction types and coefficients change as the fit-quality threshold varies.

\subsection{Representation of Interaction Matrices as Canonical Game Types}


A replicator game with \textbf{two strategies} is represented by a \(2\times2\) payoff matrix. Since we use a representation with a zero diagonal, the game is fully described by two interaction coefficients. From the perspective of sign analysis, this gives rise to six distinct game types (see Section~\ref{game_types}). For a \(2\times2\) matrix, the game types coincide with the basic interaction types: competition \((-,-)\), predation \((-,+)/(+,-)\),  cooperation \((+,+)\), amensalism \((0,-)/(-,0)\), commensalism \((0,+)/(+,0)\), and neutralism \((0,0)\).

A \textbf{three-strategy game}, represented by a \(3\times3\) matrix with a fixed zero diagonal, contains six off-diagonal interaction coefficients. Each coefficient can be negative, zero, or positive, resulting in \(3^6 = 729\) possible sign patterns. However, many of these patterns differ only by a permutation of strategies and therefore represent equivalent games. It is therefore useful to introduce a canonical representation of interaction matrices and map all equivalent games to a single canonical form, which we call a \textbf{canonical game type}. The number of non-isomorphic sign games can be determined using Burnside's lemma \cite{burnside1911theory}, which computes the number of equivalence classes under all permutations of strategies. This representation allows us to compare games independently of the ordering of senses within a lemma. When zero-valued off-diagonal interactions are included, this approach yields \textbf{138 non-isomorphic \(3\times3\) sign patterns}. For each canonical game type, we measure its frequency in our dataset by mapping the estimated interaction matrices to their corresponding canonical forms.

\section{Results}

\begin{table*}[t]
\centering
\small
\begin{tabular}{lrr}
  \hline
  \textbf{Interaction type} & \textbf{2 senses} & \textbf{3 senses} \\
  \hline
  Cooperation & \textbf{45.9\%} [42.5\%, 49.4\%] & 29.3\% [27.2\%, 31.4\%] \\
  Competition & 31.2\% [28.1\%, 34.4\%] & 22.3\% [20.4\%, 24.1\%] \\
  Predation & 21.0\% [18.3\%, 23.8\%] & \textbf{48.1\%} [45.8\%, 50.4\%] \\
  Commensalism & 1.5\% [0.7\%, 2.3\%] & 0.2\% [0.0\%, 0.4\%] \\
  Amensalism & 0.4\% [0.0\%, 0.9\%] & 0.1\% [0.0\%, 0.2\%] \\
  Neutralism & 0.0\% [0.0\%, 0.0\%] & 0.1\% [0.0\%, 0.3\%] \\
  \hline
\end{tabular}
\caption{Interaction frequencies for lemmas with training RMSE $< 0.05$. Cells show the share of sense pairs and its 95\% lemma-bootstrap confidence interval. Coefficients with $|A_{ij}| < 0.0001$ are treated as zero.}
\label{tab:interaction-ci-rmse-0.05-zero-0.0001}
\end{table*}

In our analysis, we include only lemmas with two or three word senses. This is mainly because replicator dynamics with four or more strategies produce considerably more complex interaction structures, making their interpretation substantially more difficult. Since the focus of our work is to introduce the methodology to the study sense dynamics in the first place, we focus on simpler cases that allow for a direct interpretation of the resulting interaction matrices. Out of all lemmas contained in the dataset, 1,061 contain two word senses and 687 contain three word senses. Furthermore, we considered only lemmas with at least ten temporal observations. Shorter time series do not provide sufficient information for reliable estimation of the interaction parameters. After applying this filtering criterion, the final dataset consisted of 955 lemmas with two word senses and 625 lemmas with three word senses. 
Imposing a threshold on RMSE further constraints the set of lemmas (Table~\ref{tab:interaction-ci-rmse-0.05-zero-0.0001}). While the thresholds RMSE $<0.05$ and RMSE $<0.03$ yield a reasonably large number of remaining lemmas, imposing a threshold of RMSE $<0.01$ substantially reduces the dataset (only 129 lemmas with two senses and 23 with three senses), rendering proportions of interaction types among them less reliable (Table \ref{tab:interaction-summary-2-senses} and Table \ref{tab:interaction-summary-3-senses}).


\subsection{Binary Interaction Types}

Table~\ref{tab:interaction-ci-rmse-0.05-zero-0.0001} shows that lemmas with two senses are dominated by \textbf{mutually positive interactions}, i.e., cooperation, with more than 40\% of all cases, followed by competition, and subsequently predation. Neutralism, commensialism, and amensalism are considerably less common. Note that this ordering is robust across RMSE thresholds (Table \ref{tab:interaction-summary-2-senses}) and zero-effect thresholds. In the case of RMSE $<0.05$, all pairwise differences between proportions of cooperation, competition, and predation are statistically significant. For RMSE $<0.03$, competition and predation are roughly equally frequent from a statistical point of view, given their confidence intervals (Figure \ref{fig:interaction-frequencies}). 

The picture looks different in the case of three senses. Here, lemmas with three senses exhibit a substantially higher proportion of \textbf{asymmetric interactions} corresponding to predation (almost one half). Cooperation drops to about one third of all interactions. Pure competition only accounts for less than a fourth of all cases in three-sense lemmas. These results are robust across RMSE thresholds (Table \ref{tab:interaction-summary-3-senses}) and zero-effect thresholds, and all pairwise differences between proportions among the three major interaction types are statistically significant at RMSE $<0.05$ and RMSE $<0.03$ (Figure \ref{fig:interaction-frequencies}). Neutralism, commensialism, and amensalism display vanishingly small proportions.
Examples for all interaction types (competition: \textit{efficient}; predation: \textit{relax}; cooperation: \textit{barely}) are shown in Figure \ref{fig:binary_game_examples}.

\subsection{Canonical Game Types}



For two senses, game types (Table \ref{tab:2x2_interaction}) are identical to the types of binary interactions described in the previous chapter. It is worth noting that, similarly to games with three senses, the distribution of game types is highly uneven. When zero-valued interactions are allowed, there are theoretically 138 non-isomorphic canonical sign types for three-sense games, yet most lemmas fall into only a small subset of these categories.

To describe games with three senses, in addition to time-series plots, we use \textit{phase portraits} \cite{hofbauer1998evolutionary}. These allow us to capture the dynamics of a game by visualizing trajectories under different initial conditions.

Overall, the five most frequent canonical game types (a)--(e) account for 70\% of all games (Table \ref{tab:3x3_games}). The most common type (a) $(0, -, +, -, 0, +, -, +, 0)$ represents approximately one fifth of all analyzed cases and describes words such as \textit{edition}, \textit{member}, or \textit{idea}. Examples of the resulting dynamics are shown in Figures~\ref{fig:3a1_edition} and~\ref{fig:3a2_idea}. Unlike two-sense games, these games can produce different types of dynamics depending on the initial conditions and the magnitude of individual coefficients, as is visible in the plots.

An interesting game type is (c) $(0, -, +, +, 0, -, -, +, 0)$, which corresponds in terms of its sign pattern to the dynamics of the \textit{rock--paper--scissors} (RPS) game. A true RPS game with symmetric coefficients generates periodic behavior. In our case, however, the coefficients are not symmetric, and the oscillations are either damped or amplified, as can be seen from the plots in Figures~\ref{fig:3c1_rps} for lemma \textit{curb}, ~\ref{fig:3c2_rps}  for lemma \textit{affair} and ~\ref{fig:3c3_rps}  for lemma \textit{cunning}. 

It is also worth mentioning the less frequent, but still identified, fully cooperative game type (i)  which was identified, for example, for the lemma \textit{bird} in Figure~\ref{fig:3i_bird}. These games always have a single equilibrium point, where the strategies coexist in stable proportions.

\begin{table}
  \centering
  \small
  \begin{tabular}{lcc}
    \hline
    \textbf{\makecell{Canonical\\game type}} & \textbf{Label} & \textbf{Relative frequency} \\
    \hline
    $(\mathord{\makebox[0.8em]{\ensuremath{0}}}, \mathord{\makebox[0.8em]{\ensuremath{+}}}, \mathord{\makebox[0.8em]{\ensuremath{+}}}, \mathord{\makebox[0.8em]{\ensuremath{0}}})$ & cooperation & 45.9\% \\
    $(\mathord{\makebox[0.8em]{\ensuremath{0}}}, \mathord{\makebox[0.8em]{\ensuremath{-}}}, \mathord{\makebox[0.8em]{\ensuremath{-}}}, \mathord{\makebox[0.8em]{\ensuremath{0}}})$ & competition & 31.2\% \\
    $(\mathord{\makebox[0.8em]{\ensuremath{0}}}, \mathord{\makebox[0.8em]{\ensuremath{-}}}, \mathord{\makebox[0.8em]{\ensuremath{+}}}, \mathord{\makebox[0.8em]{\ensuremath{0}}})$ & predation & 21.0\% \\
    $(\mathord{\makebox[0.8em]{\ensuremath{0}}}, \mathord{\makebox[0.8em]{\ensuremath{0}}}, \mathord{\makebox[0.8em]{\ensuremath{+}}}, \mathord{\makebox[0.8em]{\ensuremath{0}}})$ & commensalism & 1.5\% \\
    \hline
  \end{tabular}
  \caption{Canonical representations (row-wise flattened matrices) of game types identified by sign analysis for two-sense lemmas with training RMSE $< 0.05$. Only game types occurring in more than 1\% of these lemmas are shown. Off-diagonal coefficients with $|A_{ij}| < 0.0001$ are treated as zero.}
  \label{tab:2x2_interaction}
\end{table}


\begin{table}
  \centering
  \small
\begin{tabular}{lcc}
\toprule
\textbf{\makecell{Canonical\\game type}} & \textbf{Label} & \textbf{\makecell{Relative\\proportion}} \\
\midrule
$(\mathord{\makebox[0.8em]{\ensuremath{0}}}, \mathord{\makebox[0.8em]{\ensuremath{-}}}, \mathord{\makebox[0.8em]{\ensuremath{+}}}, \mathord{\makebox[0.8em]{\ensuremath{-}}}, \mathord{\makebox[0.8em]{\ensuremath{0}}}, \mathord{\makebox[0.8em]{\ensuremath{+}}}, \mathord{\makebox[0.8em]{\ensuremath{-}}}, \mathord{\makebox[0.8em]{\ensuremath{+}}}, \mathord{\makebox[0.8em]{\ensuremath{0}}})$ & (a) & \textbf{18.5\%} \\
$(\mathord{\makebox[0.8em]{\ensuremath{0}}}, \mathord{\makebox[0.8em]{\ensuremath{-}}}, \mathord{\makebox[0.8em]{\ensuremath{+}}}, \mathord{\makebox[0.8em]{\ensuremath{+}}}, \mathord{\makebox[0.8em]{\ensuremath{0}}}, \mathord{\makebox[0.8em]{\ensuremath{-}}}, \mathord{\makebox[0.8em]{\ensuremath{+}}}, \mathord{\makebox[0.8em]{\ensuremath{+}}}, \mathord{\makebox[0.8em]{\ensuremath{0}}})$ & (b) & \textbf{14.5\%} \\
$(\mathord{\makebox[0.8em]{\ensuremath{0}}}, \mathord{\makebox[0.8em]{\ensuremath{-}}}, \mathord{\makebox[0.8em]{\ensuremath{+}}}, \mathord{\makebox[0.8em]{\ensuremath{+}}}, \mathord{\makebox[0.8em]{\ensuremath{0}}}, \mathord{\makebox[0.8em]{\ensuremath{-}}}, \mathord{\makebox[0.8em]{\ensuremath{-}}}, \mathord{\makebox[0.8em]{\ensuremath{+}}}, \mathord{\makebox[0.8em]{\ensuremath{0}}})$ & (c) & \textbf{12.6\%} \\
$(\mathord{\makebox[0.8em]{\ensuremath{0}}}, \mathord{\makebox[0.8em]{\ensuremath{-}}}, \mathord{\makebox[0.8em]{\ensuremath{+}}}, \mathord{\makebox[0.8em]{\ensuremath{+}}}, \mathord{\makebox[0.8em]{\ensuremath{0}}}, \mathord{\makebox[0.8em]{\ensuremath{+}}}, \mathord{\makebox[0.8em]{\ensuremath{+}}}, \mathord{\makebox[0.8em]{\ensuremath{+}}}, \mathord{\makebox[0.8em]{\ensuremath{0}}})$ & (d) & \textbf{12.5\%} \\
$(\mathord{\makebox[0.8em]{\ensuremath{0}}}, \mathord{\makebox[0.8em]{\ensuremath{-}}}, \mathord{\makebox[0.8em]{\ensuremath{-}}}, \mathord{\makebox[0.8em]{\ensuremath{-}}}, \mathord{\makebox[0.8em]{\ensuremath{0}}}, \mathord{\makebox[0.8em]{\ensuremath{+}}}, \mathord{\makebox[0.8em]{\ensuremath{+}}}, \mathord{\makebox[0.8em]{\ensuremath{-}}}, \mathord{\makebox[0.8em]{\ensuremath{0}}})$ & (e) & \textbf{11.3\%} \\
$(\mathord{\makebox[0.8em]{\ensuremath{0}}}, \mathord{\makebox[0.8em]{\ensuremath{-}}}, \mathord{\makebox[0.8em]{\ensuremath{-}}}, \mathord{\makebox[0.8em]{\ensuremath{-}}}, \mathord{\makebox[0.8em]{\ensuremath{0}}}, \mathord{\makebox[0.8em]{\ensuremath{-}}}, \mathord{\makebox[0.8em]{\ensuremath{-}}}, \mathord{\makebox[0.8em]{\ensuremath{+}}}, \mathord{\makebox[0.8em]{\ensuremath{0}}})$ & (f) & 8.1\% \\
$(\mathord{\makebox[0.8em]{\ensuremath{0}}}, \mathord{\makebox[0.8em]{\ensuremath{-}}}, \mathord{\makebox[0.8em]{\ensuremath{+}}}, \mathord{\makebox[0.8em]{\ensuremath{-}}}, \mathord{\makebox[0.8em]{\ensuremath{0}}}, \mathord{\makebox[0.8em]{\ensuremath{+}}}, \mathord{\makebox[0.8em]{\ensuremath{+}}}, \mathord{\makebox[0.8em]{\ensuremath{+}}}, \mathord{\makebox[0.8em]{\ensuremath{0}}})$ & (g) & 6.7\% \\
$(\mathord{\makebox[0.8em]{\ensuremath{0}}}, \mathord{\makebox[0.8em]{\ensuremath{-}}}, \mathord{\makebox[0.8em]{\ensuremath{-}}}, \mathord{\makebox[0.8em]{\ensuremath{-}}}, \mathord{\makebox[0.8em]{\ensuremath{0}}}, \mathord{\makebox[0.8em]{\ensuremath{+}}}, \mathord{\makebox[0.8em]{\ensuremath{-}}}, \mathord{\makebox[0.8em]{\ensuremath{+}}}, \mathord{\makebox[0.8em]{\ensuremath{0}}})$ & (h) & 3.9\% \\
$(\mathord{\makebox[0.8em]{\ensuremath{0}}}, \mathord{\makebox[0.8em]{\ensuremath{+}}}, \mathord{\makebox[0.8em]{\ensuremath{+}}}, \mathord{\makebox[0.8em]{\ensuremath{+}}}, \mathord{\makebox[0.8em]{\ensuremath{0}}}, \mathord{\makebox[0.8em]{\ensuremath{+}}}, \mathord{\makebox[0.8em]{\ensuremath{+}}}, \mathord{\makebox[0.8em]{\ensuremath{+}}}, \mathord{\makebox[0.8em]{\ensuremath{0}}})$ & (i) & 2.0\% \\
$(\mathord{\makebox[0.8em]{\ensuremath{0}}}, \mathord{\makebox[0.8em]{\ensuremath{-}}}, \mathord{\makebox[0.8em]{\ensuremath{-}}}, \mathord{\makebox[0.8em]{\ensuremath{-}}}, \mathord{\makebox[0.8em]{\ensuremath{0}}}, \mathord{\makebox[0.8em]{\ensuremath{+}}}, \mathord{\makebox[0.8em]{\ensuremath{+}}}, \mathord{\makebox[0.8em]{\ensuremath{+}}}, \mathord{\makebox[0.8em]{\ensuremath{0}}})$ & (j) & 2.0\% \\
$(\mathord{\makebox[0.8em]{\ensuremath{0}}}, \mathord{\makebox[0.8em]{\ensuremath{-}}}, \mathord{\makebox[0.8em]{\ensuremath{+}}}, \mathord{\makebox[0.8em]{\ensuremath{+}}}, \mathord{\makebox[0.8em]{\ensuremath{0}}}, \mathord{\makebox[0.8em]{\ensuremath{+}}}, \mathord{\makebox[0.8em]{\ensuremath{+}}}, \mathord{\makebox[0.8em]{\ensuremath{-}}}, \mathord{\makebox[0.8em]{\ensuremath{0}}})$ & (k) & 1.9\% \\
$(\mathord{\makebox[0.8em]{\ensuremath{0}}}, \mathord{\makebox[0.8em]{\ensuremath{-}}}, \mathord{\makebox[0.8em]{\ensuremath{-}}}, \mathord{\makebox[0.8em]{\ensuremath{+}}}, \mathord{\makebox[0.8em]{\ensuremath{0}}}, \mathord{\makebox[0.8em]{\ensuremath{-}}}, \mathord{\makebox[0.8em]{\ensuremath{+}}}, \mathord{\makebox[0.8em]{\ensuremath{-}}}, \mathord{\makebox[0.8em]{\ensuremath{0}}})$ & (l) & 1.9\% \\

\bottomrule
\end{tabular}
  \caption{Canonical representations (row-wise flattened matrices) of game types identified by sign analysis for three-sense lemmas with training RMSE $< 0.05$. Only game types occurring in more than 1\% of these lemmas are shown. Off-diagonal coefficients with $|A_{ij}| < 0.0001$ are treated as zero.}
  \label{tab:3x3_games}
\end{table}

\section{Discussion}

Our approach and analysis reveal several interesting insights. First, we can put numbers on how common different interaction types are (Table \ref{tab:interaction-ci-rmse-0.05-zero-0.0001}). Interestingly, the relative frequencies of interaction types depends on the number of senses that a word has. While cooperation is the dominant type in the 2-sense setting (more than 40\%), interactions of senses in words with three senses are dominated by predation (just below 50\%). Competition accounts for roughly one fourth of all interactions in both settings. This suggests that more senses go in line with an increased amount of non-cooperative interactions among them. While we do not measure semantic density \text{per se}, this result seems to go against \citet{kali2024cognitive} who find that sense decline is demoted by semantic density, but rather fits to dynamics found in interactions between words where dense near semantic neighborhoods have inhibiting effects on lexical processing \cite{mirman2008attractor,chen2012competition}. Detailed analysis involving direct measurement of semantic similarities between senses as well as corresponding causal pathways is in order to shed more light on this. 

The strength of our approach is that it can not only  potential cases of cooperation but that it also lets us differentiate between instances of competition and predation, even though both entail similar long-term dynamics in the observed trajectories, namely that one of the senses gets lost eventually. The underlying interaction mechanisms in the replicator model, however, are substantially different from each other. While competition involves interactions where two senses harm each other, only one sense harms the other one in predation. Crucially, this differentiation is \textit{not} possible in the correlational analysis of time series \cite{hu2019diachronic}. So, it is interesting to see that while predation is a minority pattern in 2-sense interactions, it is the dominant interaction pattern when there are three senses, being about twice as frequent as competitive interactions. In other words, the presence of an additional sense allows for more asymmetric interactions where two senses do not oust each other. We think that the possibility of such asymmetric interactions has been overlooked in previous research that has mainly focused on competition \cite{karjus2020communicative,chen2012competition,li2024cognitive}. 

We have also shown how interaction scenarios involving multiple strategies (as operationalized through payoff matrices) can be mapped to canonical game types. While the distribution of canonical game types with two senses (Table \ref{tab:2x2_interaction}) is obviously identical with that of 2-sense interaction types, there are considerably more possible scenarios in the 3-sense setting. Surprisingly, though, the latter distribution is far from uniform, with the great majority of words belonging to one of five dominant types (Table \ref{tab:3x3_games}). Here, one scenario is particularly interesting, namely that which allows for oscillating behavior (with non-negligible 12.6\% of all words). To the best of our knowledge, research on oscillating dynamics in language change is scarce. The possibility of oscillations in cultural and linguistic evolution has been analyzed on theoretical grounds by \citet{cavalli1981cultural} and \citet{MitchenerNowak2004}, related empirically informed research is rather concerned with grammaticalization cycles \cite{hopper2003grammaticalization,blythe2021individuals} and pejoration cycles \cite{hilpert2019historical}, \textit{viz.} the euphemism treadmill. While words can hitchhike topical trends \cite{karjus2020quantifying}, from which they could potentially inherit fluctuating dynamics, our results show that oscillations can be more directly grounded in cognitively biased interactions among senses. 
Finally, the replicator equation can model dynamics of sense emergence and decline as long as there are more than two senses involved, such as in \textit{edition}, displaying a sense that has been emerging in mid-20th ct. English, but without long-lasting success (Figure \ref{fig:3a1_edition}). Two-dimensional competition models typically fail to capture such dynamics \cite{hofbauer1998evolutionary,anderson1991infectious,cavalli1981cultural}.


\section{Conclusion}

In this study, we have proposed the use of the replicator equation from evolutionary game theory for studying dynamics of sense interactions within words. Our approach relies on a well-established theoretical, i.e., mathematical, framework while at the same time taking empirical data into account. We use empirically observed frequency trajectories of word senses to fit differential equations in order to learn about patterns of interaction coefficients, i.e., payoffs. We have argued that these payoffs and their patterns are more informative than just examining correlational similarities between trajectories of interacting senses. Crucially, the data necessary to fit our models relies on high-quality word-sense disambiguation methods. Conversely, our proposed methods can contribute to the evaluation of models in the field of LSCD, by directly linking inferred trajectories with underlying experimentally testable cognitive mechanisms, such as inhibiting or facilitating effects in word processing. To what extent sense-interaction patterns are modulated by variables such as frequency, word class, or semantic properties like sense similarity or concreteness is an open question that can be, however, addressed with the methods proposed in this contribution in a principled way.

\section*{Limitations}

This work represents a study exploring the application of replicator dynamics to semantic competition in diachronic linguistic data. To the best of our knowledge, this is the first attempt to estimate interaction coefficients directly from empirical sense-frequency time series. Consequently, there is currently no directly comparable methodology against which our results can be evaluated. While this highlights the novelty of the approach, it also limits the possibility of benchmarking our findings against previous work.

Note that although we fit data to a mathematical model that is built on assumptions about mechanisms that drive the growth of strategies (here: senses), fitting such a model to data does not entail any empirically attested causal relationships. While our model allows for causal analyses on the \textit{theoretical} level (e.g., effects of parameter changes on predicted dynamics), a good fit in an \textit{empirical} analysis only means that the data are consistent with our model (and the causally mechanistic assumptions it is built on). 

\subsection*{Dataset}

Our experiments rely on the dataset of \citet{hu2019diachronic}, which combines manually defined OED senses with contextual BERT embeddings extracted from the COHA corpus. Although this dataset is currently one of the few resources providing diachronic sense-frequency information, it has several limitations.

First, it covers only English, making it difficult to assess whether the observed interaction patterns generalize across languages. Second, the available time span covers approximately 190 years. While sufficient for many semantic changes, some linguistic processes evolve over substantially longer periods.

Furthermore, the dataset inherits limitations from both of its underlying resources. COHA represents only written American English, and therefore cannot capture the full range of language use. In addition, sense assignment is performed automatically using contextual embeddings, introducing another source of noise. \citet{hu2019diachronic} report a word-sense identification accuracy of approximately 93.8\%.

\subsection*{Perturbation analysis}

To assess the robustness of our results to errors in sense assignment, we conducted a perturbation analysis using the reported word-sense identification accuracy of 93.8\% as a guide. Its complement corresponds to an approximate error rate of 6.2\%. Since the data provide aggregate sense proportions rather than the underlying counts or individual sense assignments, the number and structure of actual errors cannot be recovered. We therefore randomly perturbed the original observations at this approximate error rate. For the analysis, we selected random 20\% samples of lemmas with two senses ($n=162$) and three senses ($n=117$), and generated 20 perturbation runs for each lemma.

The perturbation procedure has a systematic artifact: it tends to decrease observations with high values and increase those with low values, thereby compressing the range of the data. The results should therefore be interpreted as assessing robustness to this particular perturbation scheme, rather than as a direct estimate of uncertainty caused by the original sense-assignment errors. The results are summarized in Tables~\ref{tab:perturbation-agreement} and \ref{tab:perturbation-summary} and in Figure~\ref{fig:perturbation-summary}. The resulting trajectories are also illustrated in the time-series plots in Figures~\ref{fig:binary_game_examples} and \ref{fig:3a1_edition}--\ref{fig:3c3_rps}.

\subsection*{Model assumptions}

Our model considers interactions only among senses belonging to the same lemma. In reality, semantic change is influenced by many additional factors, including interaction between synonymous words, changes in grammatical patterns, language contact, and broader cultural or social developments. Therefore, the estimated interaction coefficients should be interpreted as an approximation of within-lemma sense dynamics rather than a complete model of semantic change.

Replicator dynamics assume that changes in the relative frequencies of individual senses can be explained by their mutual interactions within a shared population. For lemmas with two senses, the model has a relatively constrained analytical behavior, where the frequency trajectory follows a sigmoid curve. However, some empirical trajectories exhibit substantially more complex dynamics, suggesting the influence of external factors, noise in the estimated sense frequencies, or limitations of the model assumptions. To reduce the impact of poorly fitted cases, we only analyze models with a RMSE below 0.05.

\subsection*{Parameter estimation}

Another limitation concerns the numerical identification of the model parameters. Since the estimation problem is highly nonlinear and may contain multiple local minima, the obtained interaction coefficients can depend on the initial parameter configuration. Although we mitigate this issue by using multi-restart optimization with different initializations, repeated runs may still produce slightly different parameter estimates. This uncertainty should be considered when interpreting individual interaction coefficients, especially in cases where several parameter configurations provide similarly good fits.




\section*{Acknowledgments}

We would like to express our thanks to Hannes Essfors for helpful discussion about the implementation of the replicator model, and to three anonymous reviewers for their constructive feedback. The study was supported by the Charles University, project GA UK No: 384826, by SVV project number 260 821, and by Charles University Research Center program No. 24/SSH/009.

\bibliography{custom}

@book{hofbauer1998evolutionary,
  title={Evolutionary games and population dynamics},
  author={Hofbauer, Josef and Sigmund, Karl},
  year={1998},
  publisher={Cambridge university press}
}

@article{muhlbauer2020gauser,
  title={gauseR: Simple methods for fitting Lotka-Volterra models describing Gause’s “Struggle for Existence”},
  author={M{\"u}hlbauer, Lina K and Schulze, Maximilienne and Harpole, W Stanley and Clark, Adam T},
  journal={Ecology and Evolution},
  volume={10},
  number={23},
  pages={13275--13283},
  year={2020},
  publisher={Wiley Online Library}
}

@article{ayala1973competition,
  title={Competition between species: theoretical models and experimental tests},
  author={Ayala, Francisco J and Gilpin, Michael E and Ehrenfeld, Joan G},
  journal={Theoretical population biology},
  volume={4},
  number={3},
  pages={331--356},
  year={1973},
  publisher={Elsevier}
}

@inproceedings{hu2019diachronic,
  title={Diachronic sense modeling with deep contextualized word embeddings: An ecological view},
  author={Hu, Renfen and Li, Shen and Liang, Shichen},
  booktitle={Proceedings of the 57th annual meeting of the association for computational linguistics},
  pages={3899--3908},
  year={2019}
}

@inproceedings{devlin2019bert,
  title={Bert: Pre-training of deep bidirectional transformers for language understanding},
  author={Devlin, Jacob and Chang, Ming-Wei and Lee, Kenton and Toutanova, Kristina},
  booktitle={Proceedings of the 2019 conference of the North American chapter of the association for computational linguistics: human language technologies, volume 1 (long and short papers)},
  pages={4171--4186},
  year={2019}
}

@incollection{LenaertsDeVylder2006,
  author    = {Tom Lenaerts and Bart de Vylder},
  title     = {On the Evolutionary Dynamics of Meaning-Word Associations},
  editor    = {Anton Benz and Gerhard J{\"a}ger and Robert van Rooij},
  booktitle = {Game Theory and Pragmatics},
  pages     = {263--284},
  publisher = {Palgrave Macmillan},
  address   = {London},
  year      = {2006}
}

@inproceedings{BaumannStephanRoth2023,
  author    = {Andreas Baumann and Andreas Stephan and Benjamin Roth},
  title     = {Seeing through the mess: evolutionary dynamics of lexical polysemy},
  booktitle = {Proceedings of the 2023 Conference on Empirical Methods in Natural Language Processing},
  year      = {2023}
}

@article{BaumannRitt2017,
  author  = {Andreas Baumann and Nikolaus Ritt},
  title   = {On the replicator dynamics of lexical stress: accounting for stress-pattern diversity in terms of evolutionary game theory},
  journal = {Phonology},
  volume  = {34},
  number  = {3},
  pages   = {439--471},
  year    = {2017}
}

@article{BoissonneaultVogt2021,
  author  = {Michael Boissonneault and Paul Vogt},
  title   = {A systematic and interdisciplinary review of mathematical models of language competition},
  journal = {Humanities and Social Sciences Communications},
  volume  = {8},
  number  = {1},
  pages   = {1--12},
  year    = {2021}
}

@article{deBoer2000,
  author  = {Bart de Boer},
  title   = {Self-organization in vowel systems},
  journal = {Journal of Phonetics},
  volume  = {28},
  number  = {4},
  pages   = {441--465},
  year    = {2000}
}

@incollection{CorreiaFranke2019,
  author    = {Jos{\'e} P. Correia and Michael Franke},
  title     = {Towards an Ecology of Vagueness},
  editor    = {Richard Dietz},
  booktitle = {Vagueness and Rationality in Language Use and Cognition},
  pages     = {87--113},
  publisher = {Springer},
  address   = {Cham},
  year      = {2019}
}

@article{Jaeger2007,
  author  = {Gerhard J{\"a}ger},
  title   = {The evolution of convex categories},
  journal = {Linguistics and Philosophy},
  volume  = {30},
  number  = {5},
  pages   = {551--564},
  year    = {2007}
}

@article{Kauhanen2020,
  author  = {Henri Kauhanen},
  title   = {Replicator-mutator dynamics of linguistic convergence and divergence},
  journal = {Royal Society Open Science},
  volume  = {7},
  year    = {2020},
  url     = {https://arxiv.org/pdf/2011.11768.pdf}
}

@article{LenaertsEtAl2005,
  author  = {Tom Lenaerts and Bart Jansen and Karl Tuyls and Bart de Vylder},
  title   = {The evolutionary language game: an orthogonal approach},
  journal = {Journal of Theoretical Biology},
  volume  = {235},
  number  = {4},
  pages   = {566--582},
  year    = {2005}
}

@article{MitchenerNowak2004,
  author  = {W. G. Mitchener and Martin A. Nowak},
  title   = {Chaos and language},
  journal = {Proceedings of the Royal Society B: Biological Sciences},
  volume  = {271},
  number  = {1540},
  pages   = {701--704},
  year    = {2004}
}

@inproceedings{MuehlenberndFranke2012a,
  author    = {Roland M{\"u}hlenbernd and Michael Franke},
  title     = {Signaling conventions: who learns what where and when in a social network?},
  editor    = {Thomas C. Scott-Phillips and M{\'o}nica Tamariz and Erica A. Cartmill and James R. Hurford},
  booktitle = {The Evolution of Language: Proceedings of the 9th International Conference (EVOLANG9)},
  pages     = {242--249},
  publisher = {World Scientific},
  year      = {2012}
}

@article{MuehlenberndFranke2012b,
  author  = {Roland M{\"u}hlenbernd and Michael Franke},
  title   = {Simulating the Emergence of Conventions in Small-World Networks},
  journal = {Learning},
  volume  = {2},
  year    = {2012}
}

@article{MuehlenberndSolt2022,
  author  = {Roland M{\"u}hlenbernd and Stephanie Solt},
  title   = {Modeling (im)precision in context},
  journal = {Linguistics Vanguard},
  volume  = {8},
  number  = {1},
  pages   = {113--127},
  year    = {2022}
}

@article{NowakKomarova2001,
  author  = {M. A. Nowak and N. L. Komarova},
  title   = {Towards an evolutionary theory of language},
  journal = {Trends in Cognitive Sciences},
  volume  = {5},
  number  = {7},
  pages   = {288--295},
  year    = {2001}
}

@book{Nowak2006,
  author    = {Martin A. Nowak},
  title     = {Evolutionary Dynamics: Exploring the Equations of Life},
  publisher = {The Belknap Press of Harvard University Press},
  address   = {Cambridge, Massachusetts, London, England},
  year      = {2006}
}

@article{NowakEtAl2002,
  author  = {Martin A. Nowak and Natalia L. Komarova and Partha Niyogi},
  title   = {Computational and evolutionary aspects of language},
  journal = {Nature},
  volume  = {417},
  number  = {6889},
  pages   = {611--617},
  year    = {2002}
}

@article{PageNowak2002,
  author  = {Karen M. Page and Martin A. Nowak},
  title   = {Unifying evolutionary dynamics},
  journal = {Journal of Theoretical Biology},
  volume  = {219},
  number  = {1},
  pages   = {93--98},
  year    = {2002}
}

@book{Zehentner2021,
  author    = {Eva Zehentner},
  title     = {Competition in Language Change: The Rise of the English Dative Alternation},
  publisher = {De Gruyter Mouton},
  address   = {Berlin},
  year      = {2021}
}

@article{PawlowitschEtAl2011,
  author  = {Christina Pawlowitsch and Panayotis Mertikopoulos and Nikolaus Ritt},
  title   = {Neutral stability, drift, and the diversification of languages},
  journal = {Journal of Theoretical Biology},
  volume  = {287},
  pages   = {1--12},
  year    = {2011}
}

@article{UriarteSperlich2021,
  author  = {Jos{\'e} R. Uriarte and Stefan Sperlich},
  title   = {A behavioural model of minority language shift: Theory and empirical evidence},
  journal = {PLOS ONE},
  volume  = {16},
  number  = {6},
  pages   = {e0252453},
  year    = {2021}
}

@book{lewis1969convention,
  title={Convention: A philosophical study},
  author={Lewis, David},
  year={1969},
  publisher={John Wiley \& Sons}
}

@article{Pawlowitsch2008,
  author  = {Christina Pawlowitsch},
  title   = {Why evolution does not always lead to an optimal signaling system},
  journal = {Games and Economic Behavior},
  volume  = {63},
  pages   = {203--226},
  year    = {2008}
}

@article{Nowak2000,
  author  = {Martin A. Nowak},
  title   = {The basic reproductive ratio of a word, the maximum size of a lexicon},
  journal = {Journal of Theoretical Biology},
  volume  = {204},
  number  = {2},
  pages   = {179--189},
  year    = {2000}
}

@article{muhlenbernd2025population,
  title={Population-level models of evolutionary pragmatics},
  author={M{\"u}hlenbernd, Roland and Baumann, Andreas},
  journal={Evolutionary pragmatics},
  pages={196--225},
  year={2025}
}

@inproceedings{kali2024cognitive,
  title={Cognitive Factors in Word Sense Decline},
  author={Kali, Aniket and Xu, Yang and Stevenson, Suzanne},
  booktitle={Proceedings of the Annual Meeting of the Cognitive Science Society},
  volume={46},
  year={2024}
}

@article{mirman2008attractor,
  title={Attractor dynamics and semantic neighborhood density: processing is slowed by near neighbors and speeded by distant neighbors.},
  author={Mirman, Daniel and Magnuson, James S},
  journal={Journal of Experimental Psychology: Learning, Memory, and Cognition},
  volume={34},
  number={1},
  pages={65},
  year={2008},
  publisher={American Psychological Association}
}

@article{chen2012competition,
  title={Competition and cooperation among similar representations: toward a unified account of facilitative and inhibitory effects of lexical neighbors.},
  author={Chen, Qi and Mirman, Daniel},
  journal={Psychological review},
  volume={119},
  number={2},
  pages={417},
  year={2012},
  publisher={American Psychological Association}
}

@article{karjus2020communicative,
  title={Communicative need modulates competition in language change},
  author={Karjus, Andres and Blythe, Richard A and Kirby, Simon and Smith, Kenny},
  journal={arXiv preprint arXiv:2006.09277},
  year={2020}
}

@incollection{valera2020polysemy,
    author = {Valera, Salvador},
    editor = {Aronoff, Mark},
    isbn = {9780197851463},
    title = {Polysemy Versus Homonymy},
    booktitle = {Oxford Research Encyclopedia of Linguistics},
    publisher = {Oxford University Press},
    year={2020}
}

@incollection{BaumannRitt2026,
  author    = {Baumann, Andreas and Ritt, Nikolaus},
  title     = {Evolutionary Perspectives on Natural Linguistics: Concepts and Methods},
  booktitle = {The Cambridge Handbook of Natural Linguistics},
  editor    = {Dziubalska-Ko{\l}aczyk, Katarzyna and Donegan, Patricia J. and Dressler, Wolfgang U.},
  publisher = {Cambridge University Press},
  year      = {2026}
}

@article{croft2002darwinization,
  title={The Darwinization of linguistics},
  author={Croft, William},
  journal={Selection},
  volume={3},
  number={1},
  pages={75--91},
  year={2002},
  publisher={Akad{\'e}miai Kiad{\'o}}
}

@article{li2024cognitive,
  title={How cognitive selection affects language change},
  author={Li, Ying and Breithaupt, Fritz and Hills, Thomas and Lin, Ziyong and Chen, Yanyan and Siew, Cynthia SQ and Hertwig, Ralph},
  journal={Proceedings of the National Academy of Sciences},
  volume={121},
  number={1},
  pages={e2220898120},
  year={2024},
  publisher={National Academy of Sciences}
}

@book{cavalli1981cultural,
  title={Cultural transmission and evolution: A quantitative approach},
  author={Cavalli-Sforza, Luigi Luca and Feldman, Marcus W},
  number={16},
  year={1981},
  publisher={Princeton University Press}
}

@article{blythe2021individuals,
  title={How individuals change language},
  author={Blythe, Richard A and Croft, William},
  journal={Plos one},
  volume={16},
  number={6},
  pages={e0252582},
  year={2021},
  publisher={Public Library of Science San Francisco, CA USA}
}

@article{hilpert2019historical,
  title={Historical linguistics},
  author={Hilpert, Martin},
  journal={Cognitive linguistics: A survey of linguistic subfields},
  pages={108--132},
  year={2019},
  publisher={Mouton de Gruyter Berlin}
}

@book{hopper2003grammaticalization,
  title={Grammaticalization},
  author={Hopper, Paul J and Traugott, Elizabeth Closs},
  year={2003},
  publisher={Cambridge university press}
}

@article{karjus2020quantifying,
  title={Quantifying the dynamics of topical fluctuations in language},
  author={Karjus, Andres and Blythe, Richard A and Kirby, Simon and Smith, Kenny},
  journal={Language Dynamics and Change},
  volume={10},
  number={1},
  pages={86--125},
  year={2020},
  publisher={Brill}
}

@book{anderson1991infectious,
  title={Infectious diseases of humans: dynamics and control},
  author={Anderson, Roy M and May, Robert M},
  year={1991},
  publisher={Oxford university press}
}

@article{schuster1983replicator,
  title={Replicator dynamics},
  author={Schuster, Peter and Sigmund, Karl},
  journal={Journal of theoretical biology},
  volume={100},
  number={3},
  pages={533--538},
  year={1983},
  publisher={Elsevier}
}

@book{burnside1911theory,
  title={Theory of groups of finite order},
  author={Burnside, William},
  year={1911},
  publisher={University}
}

@article{bukkuri2024cell,
  title={Cell types or cell states? An investigation of adrenergic and mesenchymal cell phenotypes in neuroblastoma},
  author={Bukkuri, Anuraag and Andersson, Stina and Mazariegos, Marina S and Brown, Joel S and Hammarlund, Emma U and Mohlin, Sofie},
  journal={Iscience},
  volume={27},
  number={12},
  year={2024},
  publisher={Elsevier}
}

@article{schlechtweg2025sense,
  title={Sense through time: diachronic word sense annotations for word sense induction and Lexical Semantic Change Detection},
  author={Schlechtweg, Dominik and Zamora-Reina, Frank D and Bravo-Marquez, Felipe and Arefyev, Nikolay},
  journal={Language Resources and Evaluation},
  volume={59},
  number={2},
  pages={1431--1465},
  year={2025},
  publisher={Springer}
}

@inproceedings{kutuzov-etal-2018-diachronic,
    title = "Diachronic word embeddings and semantic shifts: a survey",
    author = "Kutuzov, Andrey  and
      {\O}vrelid, Lilja  and
      Szymanski, Terrence  and
      Velldal, Erik",
    editor = "Bender, Emily M.  and
      Derczynski, Leon  and
      Isabelle, Pierre",
    booktitle = "Proceedings of the 27th International Conference on Computational Linguistics",
    month = aug,
    year = "2018",
    address = "Santa Fe, New Mexico, USA",
    publisher = "Association for Computational Linguistics",
    url = "https://aclanthology.org/C18-1117/",
    pages = "1384--1397"
}

@article{tahmasebi2021survey,
  title={Survey of computational approaches to lexical semantic change detection},
  author={Tahmasebi, Nina and Borin, Lars and Jatowt, Adam},
  journal={Computational approaches to semantic change},
  volume={6},
  number={1},
  year={2021},
  publisher={Language Science Press Berlin}
}

@inproceedings{schlechtweg-etal-2019-wind,
    title = "A Wind of Change: Detecting and Evaluating Lexical Semantic Change across Times and Domains",
    author = {Schlechtweg, Dominik  and
      H{\"a}tty, Anna  and
      Del Tredici, Marco  and
      Schulte im Walde, Sabine},
    editor = "Korhonen, Anna  and
      Traum, David  and
      M{\`a}rquez, Llu{\'i}s",
    booktitle = "Proceedings of the 57th Annual Meeting of the Association for Computational Linguistics",
    month = jul,
    year = "2019",
    address = "Florence, Italy",
    publisher = "Association for Computational Linguistics",
    url = "https://aclanthology.org/P19-1072/",
    doi = "10.18653/v1/P19-1072",
    pages = "732--746"
}

@inproceedings{lietard2026cale,
  title={Cale: Concept-aligned embeddings for both within-lemma and inter-lemma sense differentiation},
  author={Li{\'e}tard, Bastien and Loiseau, Gabriel},
  booktitle={Proceedings of the 19th Conference of the European Chapter of the Association for Computational Linguistics (Volume 1: Long Papers)},
  pages={1086--1100},
  year={2026}
}

@inproceedings{schlechtweg2020semeval,
  title={SemEval-2020 task 1: Unsupervised lexical semantic change detection},
  author={Schlechtweg, Dominik and McGillivray, Barbara and Hengchen, Simon and Dubossarsky, Haim and Tahmasebi, Nina},
  booktitle={Proceedings of the fourteenth workshop on semantic evaluation},
  pages={1--23},
  year={2020}
}

\appendix

\section{Appendix}
\label{sec:appendix}

In what follows, this appendix shows robustness analyses and trajectories for a set of representative examples in our dataset, covering different types of games (2- and 3-player games).

\begin{figure*}[t]
    \centering

    \includegraphics[width=0.48\linewidth]{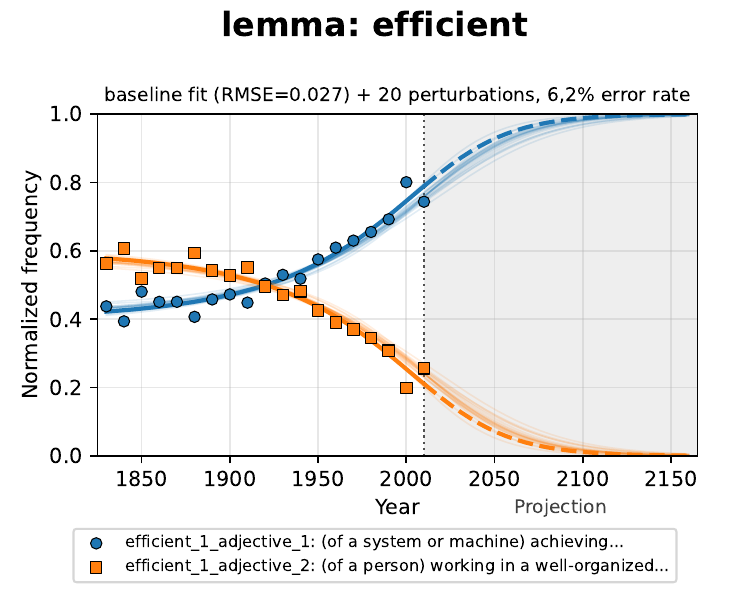}
    \hfill
    \includegraphics[width=0.48\linewidth]{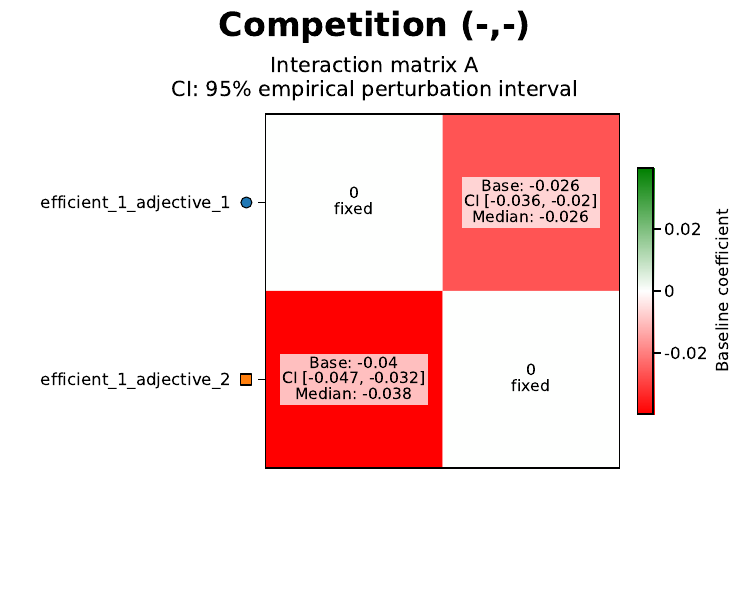}

    \vspace{0.5em}

    \includegraphics[width=0.48\linewidth]{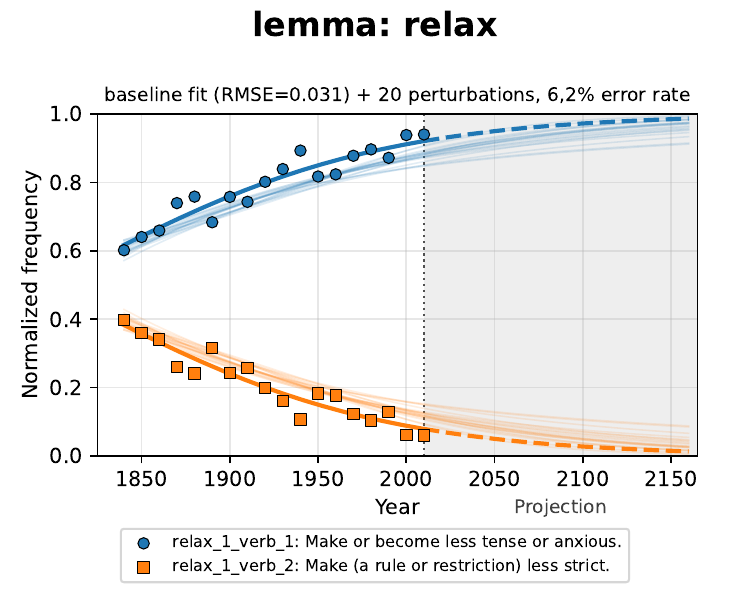}
    \hfill
    \includegraphics[width=0.48\linewidth]{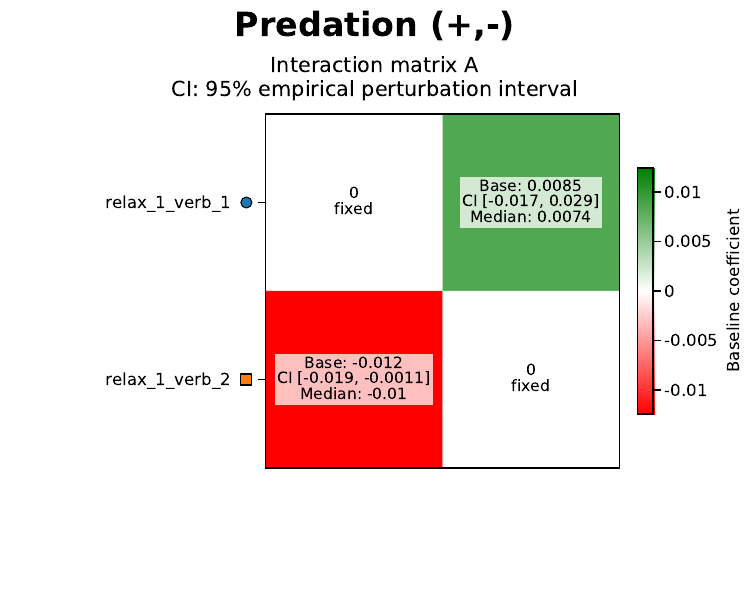}

    \vspace{0.5em}

    \includegraphics[width=0.48\linewidth]{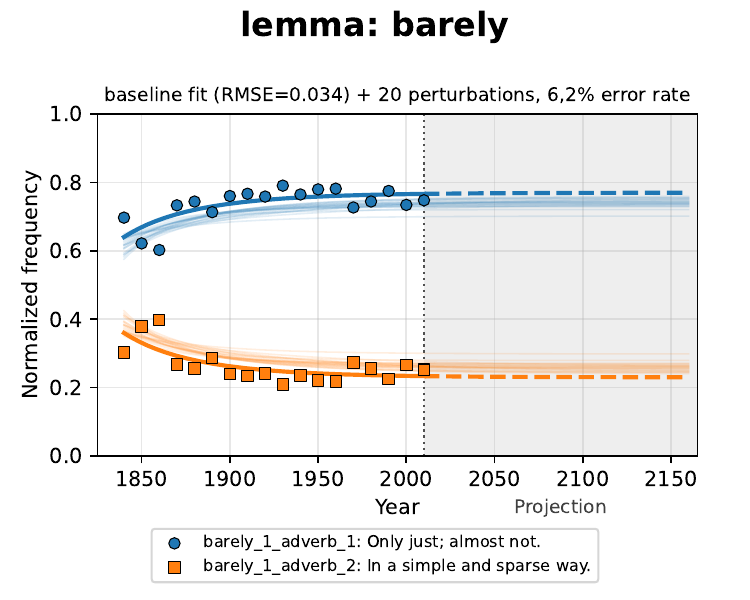}
    \hfill
    \includegraphics[width=0.48\linewidth]{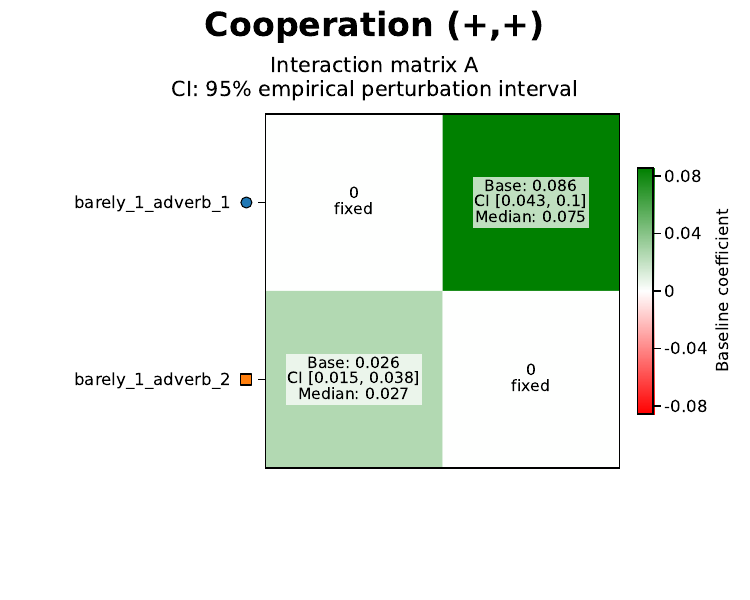}

    \caption{Examples of three interaction types among polysemous lemmas with two senses in the OED dataset. The replicator model fits the observed data (baseline fit). Solid lines show the baseline fit over the observed period; dashed lines show its extrapolation beyond that period. Thin lines show the 20 fits obtained in the perturbation analysis, using a 6.2\% error rate, corresponding to the reported accuracy of 93.8\% in the source data. \textit{Efficient} illustrates competition, with both interaction coefficients negative. \textit{Relax} illustrates predation, with one positive and one negative coefficient. \textit{Barely} illustrates cooperation, with both coefficients positive. Under competition and predation, one sense becomes dominant, whereas under cooperation both senses persist, with usage shared between them. These hypothetical extrapolations illustrate the possible long-term outcomes of each interaction.}
    
    \label{fig:binary_game_examples}
\end{figure*}

\begin{figure*}[t]
    \centering

    \includegraphics[width=0.48\linewidth]{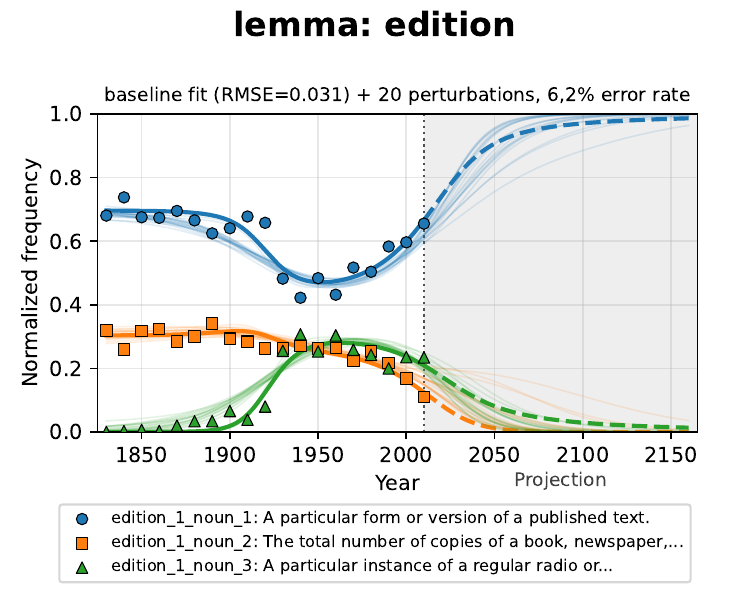}
    \hfill
    \includegraphics[width=0.48\linewidth]{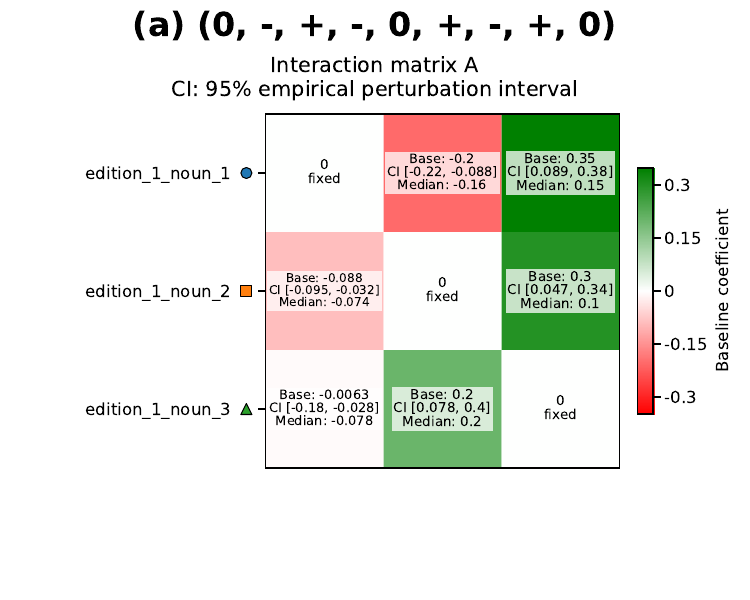}
    
    \caption{Example of canonical game type (a), represented by the sign pattern $(0, -, +, -, 0, +, -, +, 0)$. One sense becomes dominant, while the proportions of the other two approach zero.}
    \label{fig:3a1_edition}
    \vspace{0.5em}

    \includegraphics[width=0.48\linewidth]{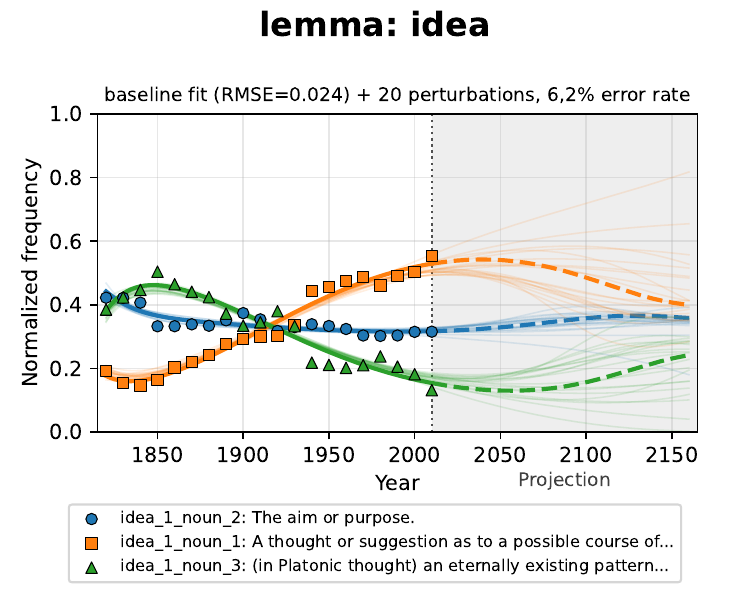}
    \hfill
    \includegraphics[width=0.48\linewidth]{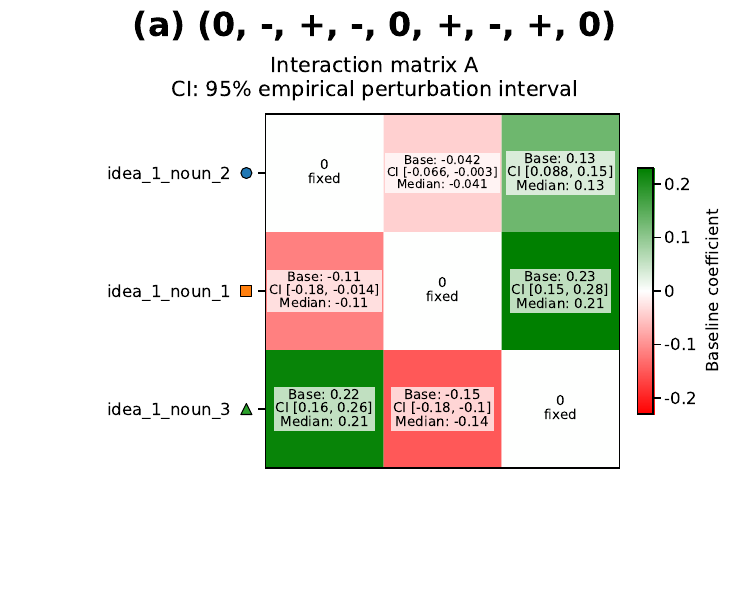}

    \caption{Another example of canonical game type (a), represented by the sign pattern $(0, -, +, -, 0, +, -, +, 0)$. Here, the senses oscillate. Unlike in the two-sense case, this shows that the same sign pattern can produce different dynamics in a three-sense system. Trajectories from the perturbation fits also vary substantially in the projection.}
    \label{fig:3a2_idea}    
    \vspace{0.5em}

    \includegraphics[width=0.48\linewidth]{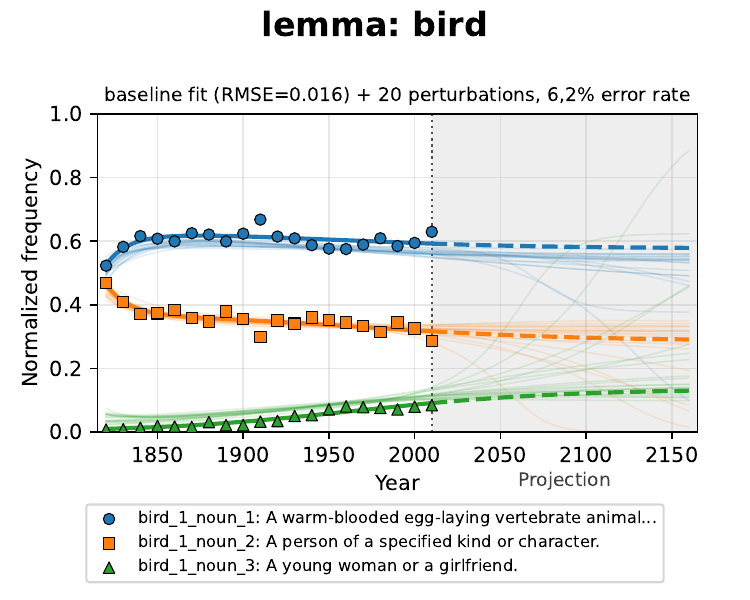}
    \hfill
    \includegraphics[width=0.48\linewidth]{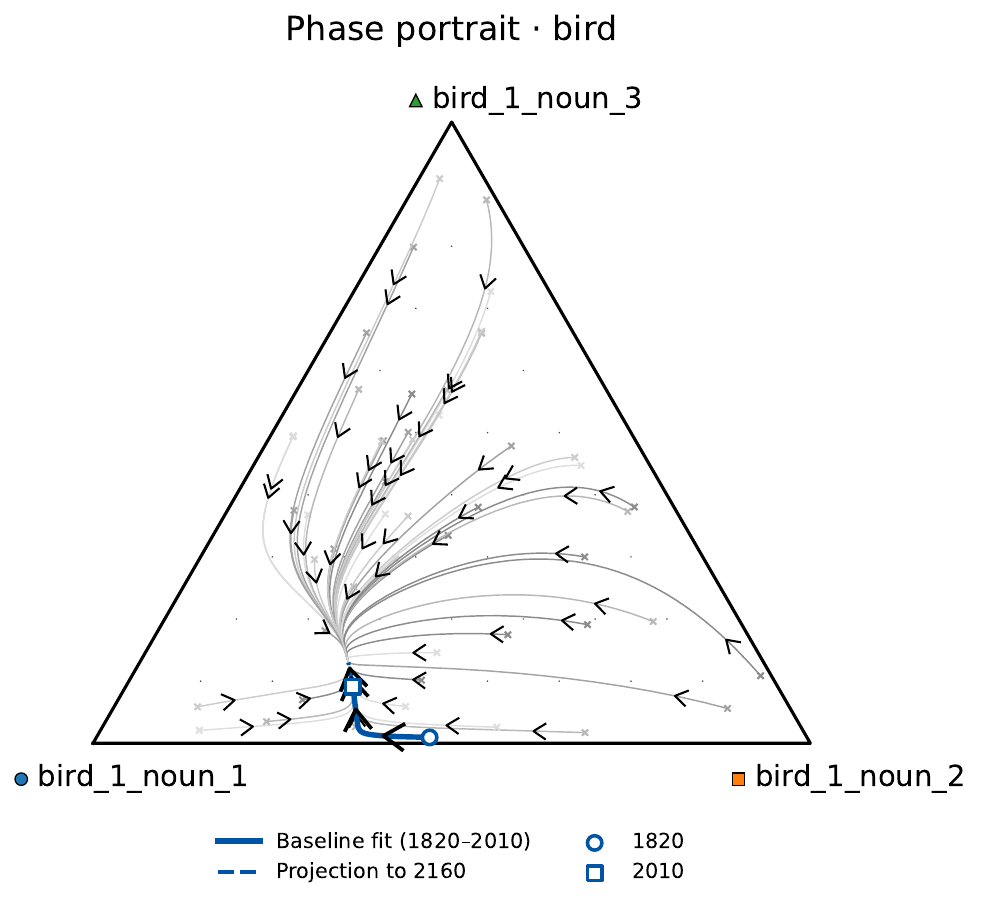}

    \caption{Example of canonical game type (i), represented by the sign pattern $(0, +, +, +, 0, +, +, +, 0)$, with all off-diagonal coefficients positive. The dynamics converge to a stable coexistence equilibrium. This is visible in both the time-series plot and the phase portrait, where all trajectories converge to the same point.}
    \label{fig:3i_bird}
\end{figure*}

\begin{figure*}[t]
    \centering

    \includegraphics[width=0.48\linewidth]{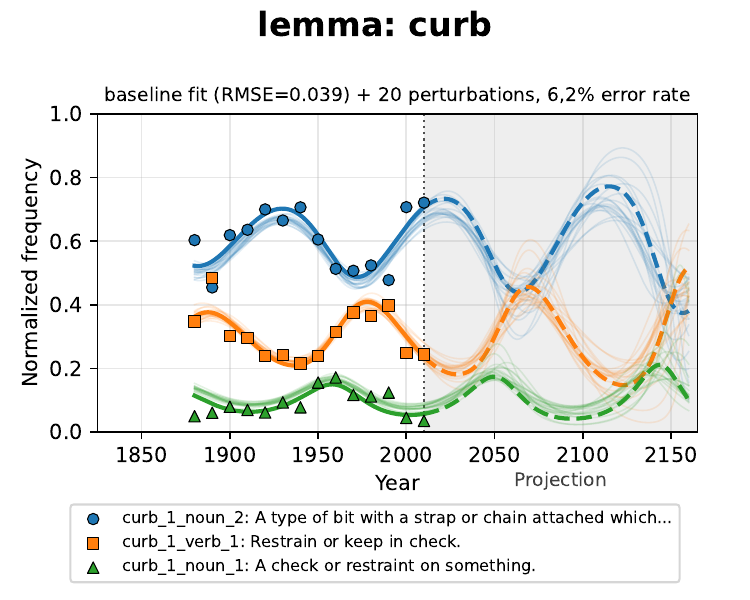}
    \hfill
    \includegraphics[width=0.48\linewidth]{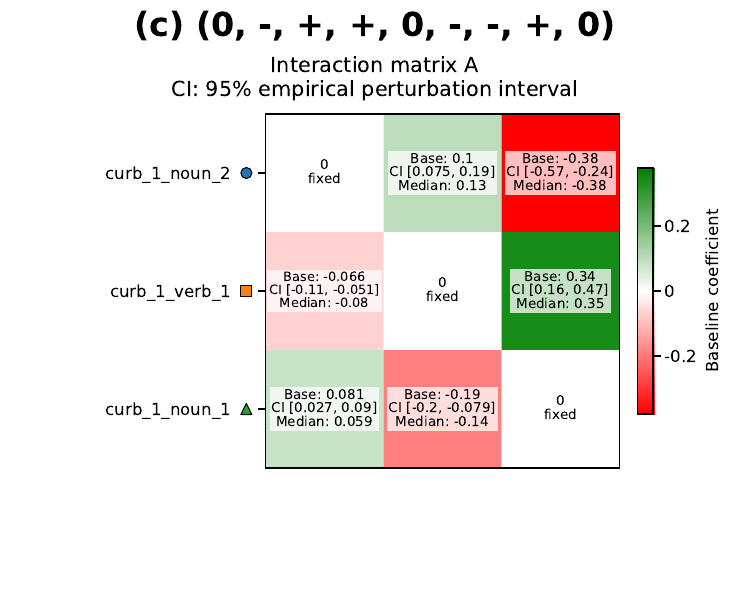}

    \caption{Example of canonical game type (c), represented by the sign pattern $(0, -, +, +, 0, -, -, +, 0)$ and corresponding to rock--paper--scissors (RPS) dynamics. In the original ordering of the senses, the interaction matrix has the permuted sign pattern $(0, +, -, -, 0, +, +, -, 0)$. The plotted trajectories exhibit periodic oscillations, illustrating the characteristic cyclic dynamics of RPS interactions.}
    \label{fig:3c1_rps}
 
    \includegraphics[width=0.48\linewidth]{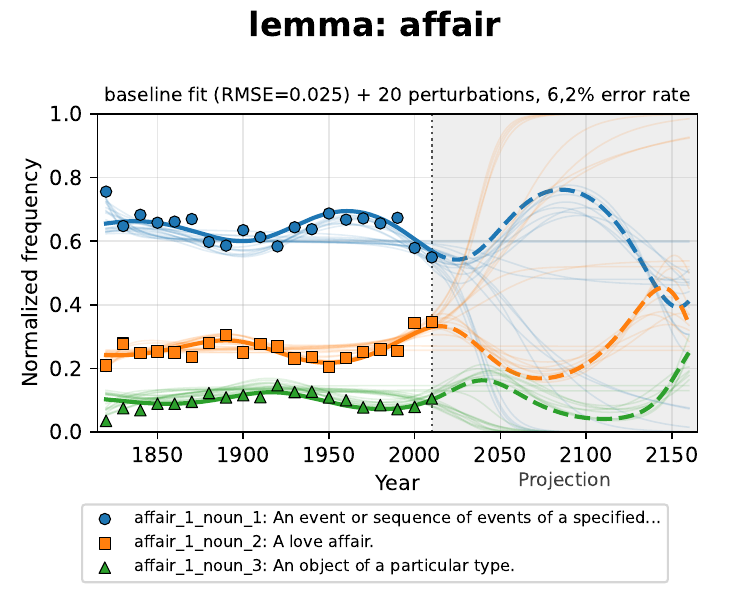}
    \hfill
    \includegraphics[width=0.48\linewidth]{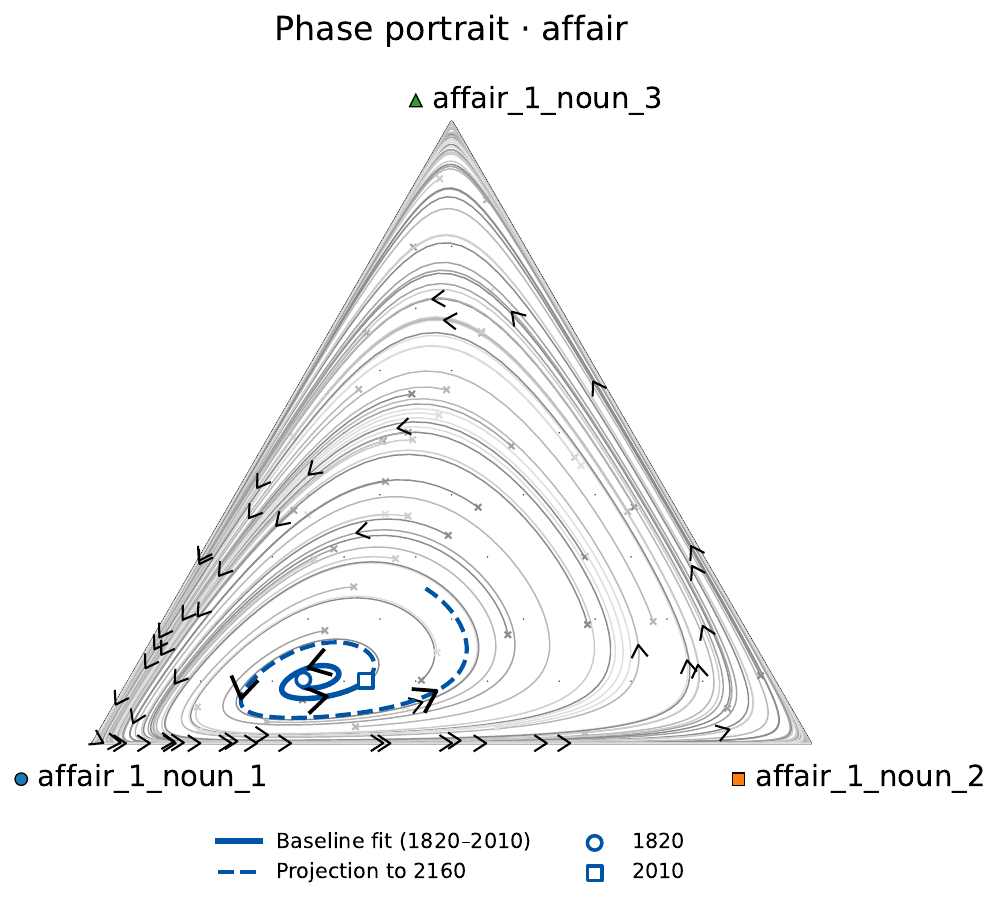}

    \caption{Another example of canonical game type (c), represented by the sign pattern $(0, -, +, +, 0, -, -, +, 0)$. The system exhibits oscillations of increasing amplitude around an unstable equilibrium, leading to cyclic changes in sense frequencies.}
    \label{fig:3c2_rps}
 
    \includegraphics[width=0.48\linewidth]{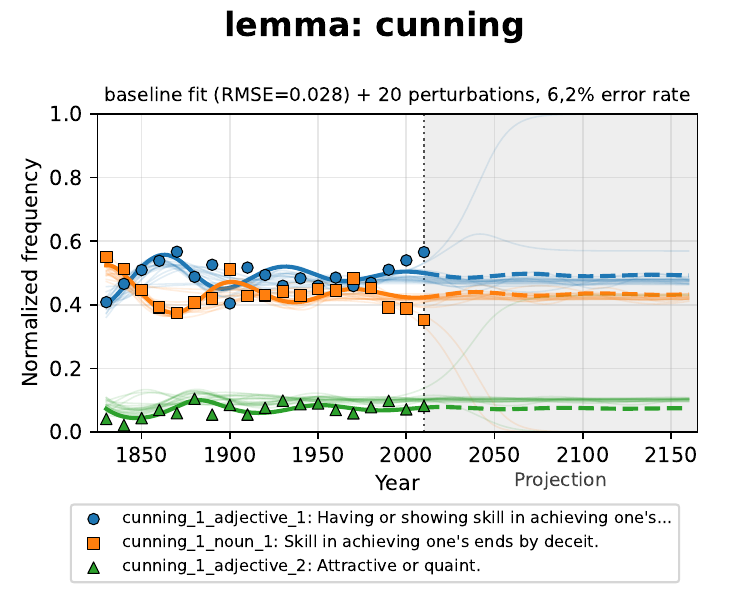}
    \hfill
    \includegraphics[width=0.48\linewidth]{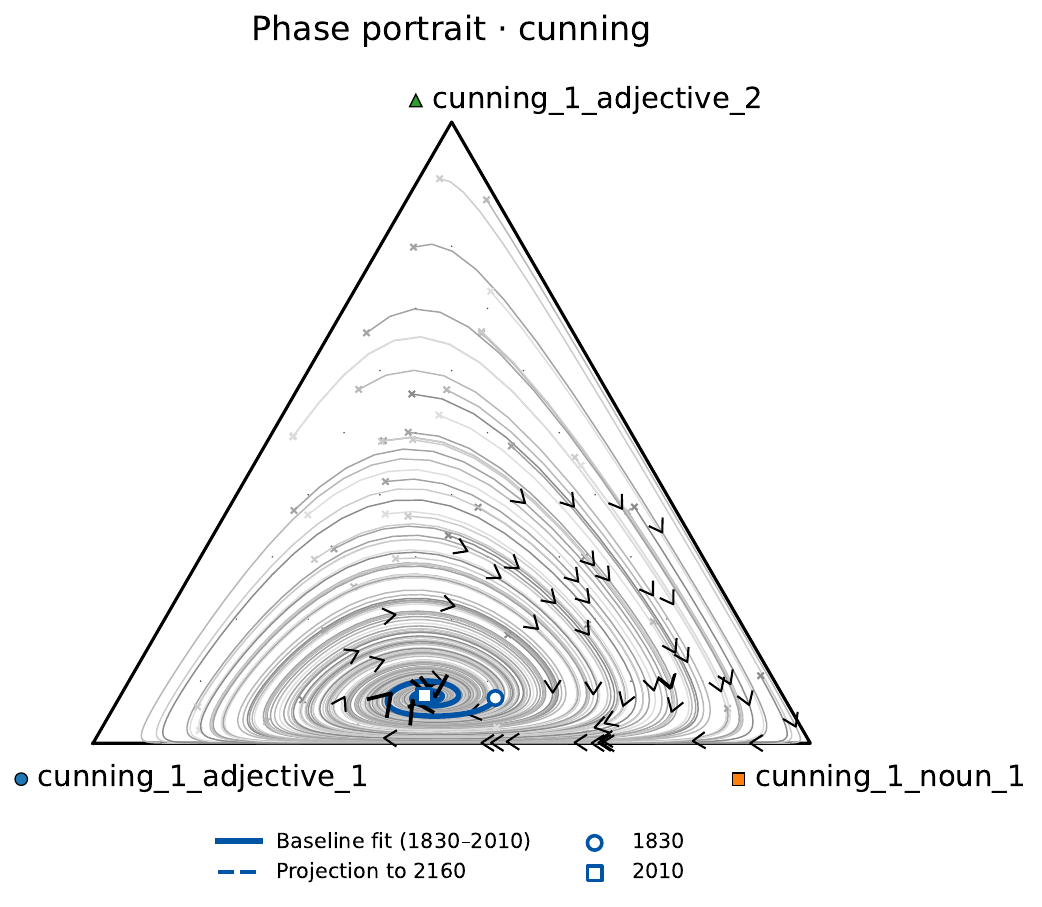}

    \caption{Another example of canonical game type (c), represented by the sign pattern $(0, -, +, +, 0, -, -, +, 0)$. The trajectories exhibit damped oscillations around a stable coexistence equilibrium and converge to it.}
    \label{fig:3c3_rps}
\end{figure*}

\begin{figure*}[t]
    \centering
    \includegraphics[width=0.48\linewidth]{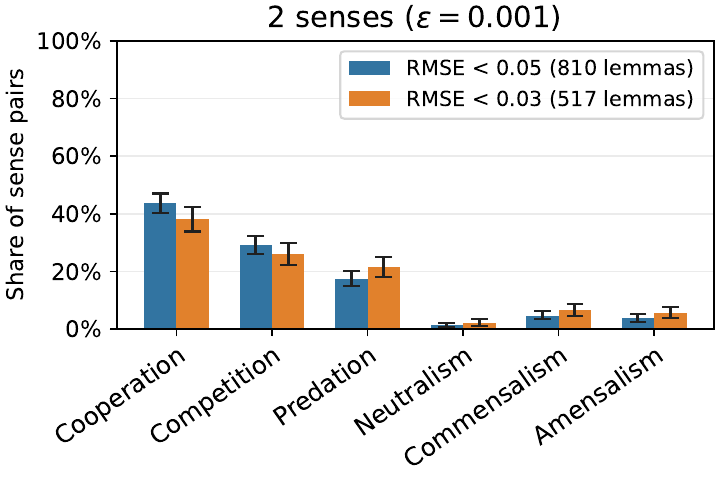}
    \hfill
    \includegraphics[width=0.48\linewidth]{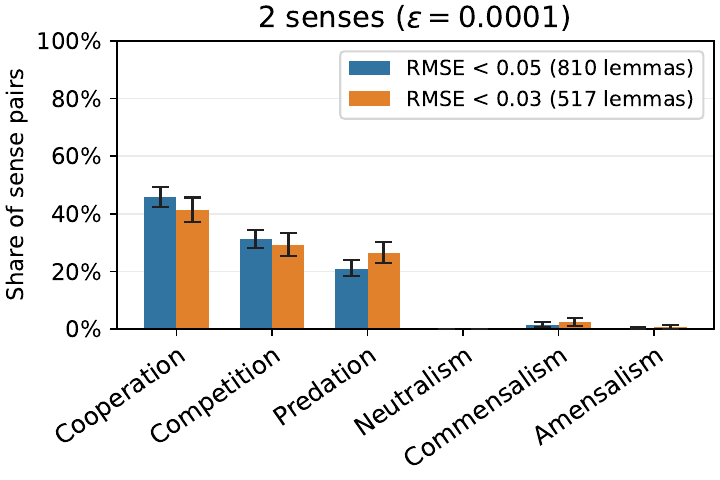}

    \par\smallskip

    \includegraphics[width=0.48\linewidth]{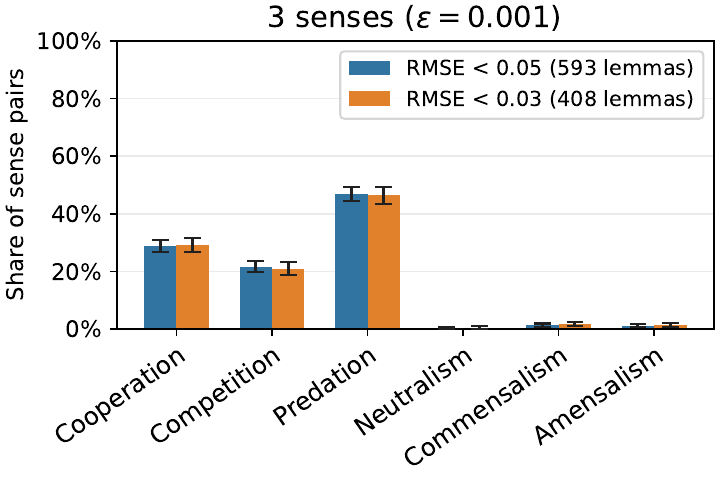}
    \hfill
    \includegraphics[width=0.48\linewidth]{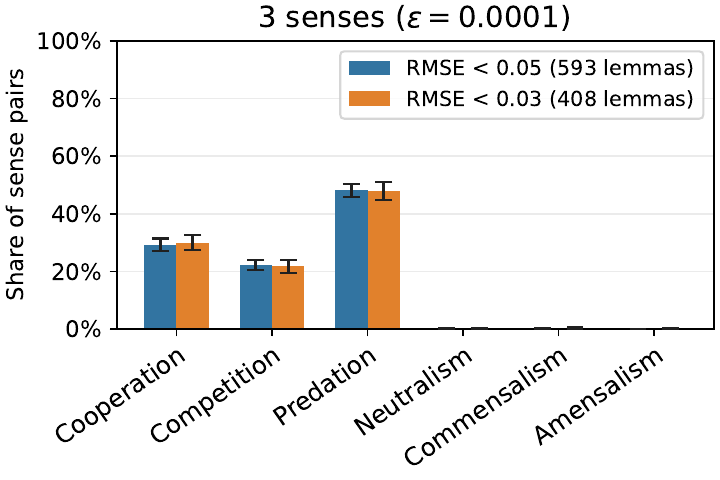}

    \caption{Proportions of sense pairs by interaction type for lemmas with two
    senses (top) and three senses (bottom). For interaction classification,
    a payoff coefficient $A_{ij}$ is treated as zero if $|A_{ij}| < \varepsilon$,
    with $\varepsilon = 0.001$ in the left panels and $\varepsilon = 0.0001$
    in the right panels. Bars show results for two training RMSE cutoffs:
    0.05 and 0.03. Error bars show 95\% confidence intervals obtained by
    resampling whole lemmas.}
    \label{fig:interaction-frequencies}
\end{figure*}

\begin{figure*}[t]
    \centering
    \includegraphics[width=0.48\linewidth]{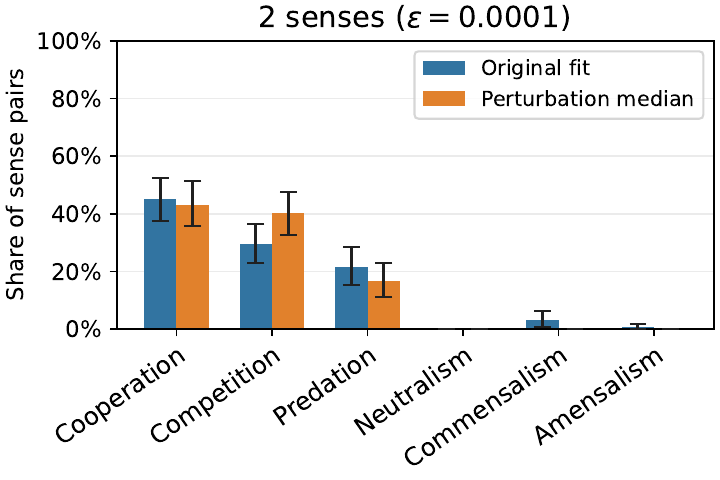}
    \hfill
    \includegraphics[width=0.48\linewidth]{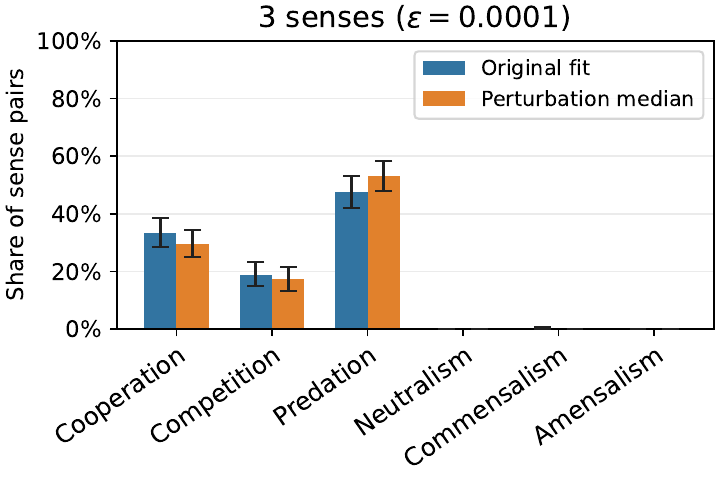}
    \caption{Distribution of interaction types among sense pairs for matched lemmas with two senses
    (left) and three senses (right). Original fit uses payoff matrices fitted to the original
    trajectories. Perturbation median uses one matrix per lemma, formed by taking the median of each
    coefficient across successful perturbation runs with training RMSE $< 0.05$. Error bars show 95\%
    percentile bootstrap confidence intervals obtained by resampling whole lemmas with replacement
    within each group, using the same resampled lemmas for both series.}
    \label{fig:perturbation-summary}
\end{figure*}

\begin{table*}[t]
\centering
\small
\begin{tabular}{lrrrr}
  \hline
  \textbf{Interaction type} & \textbf{All selected} & \textbf{RMSE $< 0.05$} & \textbf{RMSE $< 0.03$} & \textbf{RMSE $< 0.01$} \\
  \hline
  Cooperation & \textbf{49.0\%} & \textbf{45.9\%} & \textbf{41.4\%} & \textbf{34.9\%} \\
  Competition & 29.8\% & 31.2\% & 29.2\% & 20.9\% \\
  Predation & 19.6\% & 21.0\% & 26.5\% & 34.1\% \\
  Commensalism & 1.3\% & 1.5\% & 2.3\% & 7.8\% \\
  Amensalism & 0.3\% & 0.4\% & 0.6\% & 2.3\% \\
  Neutralism & 0.0\% & 0.0\% & 0.0\% & 0.0\% \\
  \hline
  Lemmas & 955 & 810 & 517 & 129 \\
  Sense pairs & 955 & 810 & 517 & 129 \\
  \hline
\end{tabular}
\caption{Distribution of interaction types among sense pairs for lemmas with \textbf{2 senses}. All lemmas have at least 99\% sense coverage. RMSE cutoffs apply to training fits. For interaction classification, a payoff coefficient $A_{ij}$ is treated as zero if $|A_{ij}| < 0.0001$.}
\label{tab:interaction-summary-2-senses}
\end{table*}

\begin{table*}[t]
\centering
\small
\begin{tabular}{lrrrr}
  \hline
  \textbf{Interaction type} & \textbf{All selected} & \textbf{RMSE $< 0.05$} & \textbf{RMSE $< 0.03$} & \textbf{RMSE $< 0.01$} \\
  \hline
  Cooperation & 29.9\% & 29.3\% & 29.9\% & \textbf{39.1\%} \\
  Competition & 22.0\% & 22.3\% & 21.7\% & 26.1\% \\
  Predation & \textbf{47.8\%} & \textbf{48.1\%} & \textbf{47.9\%} & 31.9\% \\
  Commensalism & 0.2\% & 0.2\% & 0.2\% & 2.9\% \\
  Amensalism & 0.1\% & 0.1\% & 0.1\% & 0.0\% \\
  Neutralism & 0.1\% & 0.1\% & 0.2\% & 0.0\% \\
  \hline
  Lemmas & 625 & 593 & 408 & 23 \\
  Sense pairs & 1875 & 1779 & 1224 & 69 \\
  \hline
\end{tabular}
\caption{Distribution of interaction types among sense pairs for lemmas with \textbf{3 senses}. All lemmas have at least 99\% sense coverage. RMSE cutoffs apply to training fits. For interaction classification, a payoff coefficient $A_{ij}$ is treated as zero if $|A_{ij}| < 0.0001$.}
\label{tab:interaction-summary-3-senses}
\end{table*}

\begin{table*}[t]
\centering
\small
\begin{tabular}{lrr}
  \hline
  \textbf{Measure} & \textbf{2 senses} & \textbf{3 senses} \\
  \hline
  Coefficient sign agreement & 74.98\% [71.31\%, 78.53\%] & 73.25\% [70.38\%, 76.13\%] \\
  Whole-matrix sign agreement & 63.86\% [58.33\%, 69.23\%] & 32.69\% [27.44\%, 37.99\%] \\
  \hline
  Spearman $\rho$ & 0.8343 & 0.7879 \\
  Permutation $p$-value & 0.0001 & 0.0001 \\
  Lemmas & 162 & 117 \\
  \hline
\end{tabular}
\caption{Robustness to perturbation for lemmas with two and three senses. The analysis uses random 20\% samples of lemmas with two senses ($n=162$) and three senses ($n=117$). Successful baseline fits with training RMSE $< 0.05$ are compared with all successful perturbation fits. Sign agreement is calculated over off-diagonal coefficients, treating $|A_{ij}| \leq 0.0001$ as zero. Whole-matrix agreement requires every off-diagonal sign to match. Agreement is averaged equally across lemmas and reported with 95\% lemma-bootstrap confidence intervals. Spearman correlation compares baseline coefficients with the corresponding per-lemma median perturbation coefficients. The two-sided permutation test shuffles whole lemmas.}
\label{tab:perturbation-agreement}
\end{table*}

\begin{table*}[t]
\centering
\small
\begin{tabular}{lrrrr}
  \hline
  & \multicolumn{2}{c}{\textbf{2 senses}} & \multicolumn{2}{c}{\textbf{3 senses}} \\
  \cline{2-3}\cline{4-5}
  \textbf{Interaction type} & \textbf{Original fit} & \textbf{Perturbation median} & \textbf{Original fit} & \textbf{Perturbation median} \\
  \hline
  Cooperation & \textbf{45.1\%} & \textbf{43.2\%} & 33.3\% & 29.7\% \\
  Competition & 29.6\% & 40.1\% & 18.9\% & 17.2\% \\
  Predation & 21.6\% & 16.7\% & \textbf{47.5\%} & \textbf{53.1\%} \\
  Commensalism & 3.1\% & 0.0\% & 0.3\% & 0.0\% \\
  Amensalism & 0.6\% & 0.0\% & 0.0\% & 0.0\% \\
  Neutralism & 0.0\% & 0.0\% & 0.0\% & 0.0\% \\
  \hline
  Lemmas & 162 & 162 & 118 & 118 \\
  Sense pairs & 162 & 162 & 354 & 354 \\
  \hline
\end{tabular}
\caption{Distribution of interaction types among sense pairs for matched lemmas with two or three senses. The analysis uses random 20\% samples of lemmas with two senses ($n=162$) and three senses ($n=117$). Original fits and successful perturbation runs have training RMSE $< 0.05$. Perturbation median uses one payoff matrix per lemma, with coefficients given by their medians across qualifying runs. Coefficients with $|A_{ij}| < 0.0001$ are treated as zero.}
\label{tab:perturbation-summary}
\end{table*}

\end{document}